\pdfoutput=1
\documentclass{article}

\def\paperversion{camera} 
\newif\ifreview \newif\ifarxiv
\def\versionreview{review}\def\versioncamera{camera}\def\versionarxiv{arxiv}
\ifx\paperversion\versionreview \reviewtrue \fi
\ifx\paperversion\versionarxiv \arxivtrue \fi
\ifx\paperversion\versioncamera \else \ifreview \else \ifarxiv \else
  \errmessage{Unknown \string\paperversion: use review, camera or arxiv} \fi \fi \fi

\PassOptionsToPackage{table}{xcolor}
\usepackage{iclr2027_conference,times}

\usepackage{amsmath,amsfonts,bm}

\def\eqref#1{equation~\ref{#1}}

\def\1{\bm{1}}

\DeclareMathAlphabet{\mathsfit}{\encodingdefault}{\sfdefault}{m}{sl}
\SetMathAlphabet{\mathsfit}{bold}{\encodingdefault}{\sfdefault}{bx}{n}

\usepackage[backref=page]{hyperref}
\usepackage{url}

\usepackage{graphicx}
\usepackage{amsmath}
\usepackage{amssymb}
\usepackage{booktabs}
\usepackage{multirow}
\usepackage{subcaption}
\usepackage{xcolor}
\usepackage{pifont}
\usepackage[table]{xcolor}
\usepackage{caption}
\usepackage{tikz}
\usepackage{wrapfig}
\usepackage{nicematrix}
\usepackage{pgfplots}
\usetikzlibrary{arrows.meta}
\pgfplotsset{compat=1.18}
\usepackage{enumitem}
\usepackage{xspace}
\usepackage{stmaryrd}
\usepackage{titletoc}

\definecolor{linkblue}{RGB}{0,84,147}
\definecolor{ours_color}{rgb}{0.92, 0.97, 1}
\definecolor{dataset_gray}{gray}{0.97}
\definecolor{lightgray}{rgb}{0.97,0.97,0.97}

\definecolor{nicegreen}{RGB}{34,139,34}
\newcommand\eliast[1]{\textcolor{nicegreen}{#1}}

\renewcommand\eliast[1]{#1}

\definecolor{marc_color}{RGB}{214,90,0}

\definecolor{darkpink}{RGB}{231,84,128}

\ifreview
\definecolor{rebuttal_color}{RGB}{0,84,200}
\else
\definecolor{rebuttal_color}{RGB}{0,0,0}
\fi
\ifreview
\newcommand{\rebuttal}[1]{{\color{rebuttal_color}#1}}
\else
\newcommand{\rebuttal}[1]{{#1}}
\fi
\hypersetup{
  colorlinks=true,
  linkcolor=linkblue,
  citecolor=linkblue,
  urlcolor=linkblue,
}
\renewcommand*{\backref}[1]{}

\newcommand{\ours}{AWD\xspace}

\newcommand{\oursrow}{%
    \rowcolor{ours_color}\cellcolor{dataset_gray}%
}

\newcommand{\datasetrow}{\rule[-0.6ex]{0pt}{2.5ex}}

\newif\ifnewnotation
\newnotationtrue
\ifnewnotation
\newcommand\Image{I}
\newcommand\Text{T}
\newcommand\img{\text{v}}
\newcommand\txt{\text{t}}
\newcommand\ia{i}
\newcommand\ib{b}
\newcommand\vect[1]{\mathbf{#1}}
\newcommand\featimg[1]{\vect{h}_{#1}}
\newcommand\embedimg[1]{\vect{v}_{#1}}
\newcommand\embedtxt[1]{\vect{t}_{#1}}
\newcommand\imgtotxt{\img\shortrightarrow\txt}
\newcommand\txttoimg{\txt\shortrightarrow\img}
\newcommand\probaimgtotxt[1]{p_{\imgtotxt,#1}}
\newcommand\probatxttoimg[1]{p_{\txttoimg,#1}}
\newcommand\stu{{\mathrm S}}
\newcommand\tea{{\mathrm T}}
\newcommand\stutotea{\stu\shortrightarrow\tea}
\newcommand\step{n}
\else
\newcommand\Image{x}
\newcommand\Text{y}
\newcommand\img{\text{v}}
\newcommand\txt{\text{t}}
\newcommand\ia{i}
\newcommand\ib{k}
\newcommand\vect[1]{\mathbf{#1}}
\newcommand\featimg[1]{\vect{h}_{#1}}
\newcommand\embedimg[1]{\vect{v}_{#1}}
\newcommand\embedtxt[1]{\vect{z}_{#1}}
\newcommand\imgtotxt{\img\shortrightarrow\txt}
\newcommand\txttoimg{\txt\shortrightarrow\img}
\newcommand\probaimgtotxt[1]{p_{#1,\imgtotxt}}
\newcommand\probatxttoimg[1]{p_{#1,\txttoimg}}
\newcommand\stu{{\mathrm S}}
\newcommand\tea{{\mathrm T}}
\newcommand\stutotea{\stu\shortrightarrow\tea}
\newcommand\step{t}
\fi

\graphicspath{{imgs/}{figs/}}
\title{Don't Drop the Weak Pairs: Alignment-Aware Distillation of Vision-Language Models}

\ifreview
\author{Anonymous authors \\
Paper under double-blind review}
\else
\author{Marc Lafon$^{1}$ \enspace Elias Ramzi$^{1}$ \enspace Monika Wysocza\'{n}ska$^{1}$ \enspace Spyros Gidaris$^{1}$ \enspace Renaud Marlet$^{1,2}$ \\[4pt]
\makebox[\dimexpr\textwidth-2\tabcolsep\relax][c]{\normalfont $^{1}$Valeo.ai} \\
\makebox[\dimexpr\textwidth-2\tabcolsep\relax][c]{\normalfont $^{2}$LIGM, CNRS, Univ Gustave Eiffel, ENPC, Institut Polytechnique de Paris, France}}
\iclrfinalcopy
\fi

\begin{document}

\maketitle
\ifarxiv \lhead{Preprint} \fi

\begin{abstract}

Large-scale vision-language pretraining strongly benefits from data filtering, as poorly aligned image-text pairs provide noisy contrastive supervision and are often better discarded. We show that this intuition does not fully carry over to vision-language distillation. During distillation, weakly aligned pairs may indeed be harmful to the image-text contrastive objective but still provide valuable teacher supervision through feature, relation, or representation distillation. Rather than removing such samples, we propose to adapt how they are used. Specifically, we introduce \rebuttal{Alignment-aWare Distillation (\ours),} a soft-gating mechanism that uses the teacher's image-text similarity to modulate, on a per-sample basis, alignment-sensitive objectives while preserving knowledge distillation. Well-aligned pairs receive stronger contrastive supervision, while weakly aligned pairs rely more heavily on the teacher signal. The gate is computed \rebuttal{from the teacher already used for distillation}, adding \rebuttal{little to no} overhead. Across {\small CC12M} and {\small DataComp-M} datasets, our approach consistently improves {\small CLIP-KD} and remains complementary to adaptive data selection methods such as {\small ACID}. We further show that {\small\ours} also improves {\small TIPSv2} distillation, demonstrating that its benefits extend across distillation recipes. Our results suggest that, for vision-language distillation, \rebuttal{weakly aligned} pairs are better reweighted than discarded. Code and pretrained weights will be open-sourced.

\end{abstract}
\section{Introduction}
\label{sec:intro}

Contrastive vision-language models such as CLIP~\citep{radford2021clip} and SigLIP~\citep{zhai2023siglip} have become central components of modern multimodal systems~\citep{liu2023llava, beyer2024paligemma, singer2023makeavideo, bai2025qwen3, team2026qwen3}. However, as their performance scales strongly with model capacity, the most capable models~\citep{chen2024internvl, sun2024evaclip18b, bolya2025pe} are often too large and computationally expensive for practical deployment. A common strategy is therefore to first train a large vision-language model and subsequently transfer its knowledge to a smaller student through knowledge distillation~\citep{wu2023tinyclip, DBLP:conf/cvpr/YangAHBYYDX24}. This strategy makes it possible to retain much of the representational strength of large-scale models while producing compact models that are substantially cheaper to deploy, serve, and adapt. This makes effective and efficient vision-language distillation increasingly important.

\begin{figure}[t]
    \centering
    \definecolor{introblue}{HTML}{1A4A90}\definecolor{introfill}{HTML}{D6DEEB}
    \definecolor{introlow}{HTML}{E0952C}\definecolor{introlowtext}{HTML}{B9690A}\definecolor{introhigh}{HTML}{208592}
    \definecolor{introbarkd}{HTML}{9DBFE0}\definecolor{introbaraw}{HTML}{1F4E79}\definecolor{introbaredge}{HTML}{1A2A3A}
    \definecolor{introink}{HTML}{222222}\definecolor{intromuted}{HTML}{555555}
    \begin{tikzpicture}[
        paircaption/.style={font=\scriptsize\itshape, text=introink, align=center, inner sep=1pt, anchor=north,
            execute at begin node={\hyphenpenalty=10000\exhyphenpenalty=10000}},
        leader/.style={dashed, line width=0.6pt},
    ]
    \begin{axis}[
        name=dist, at={(0cm,0cm)}, anchor=south west,
        scale only axis, width=6.6cm, height=4.4cm,
        axis lines=left,
        axis line style={-{Stealth[length=4pt, width=3pt]}, introink, line width=0.5pt},
        xmin=-0.08, xmax=0.56, ymin=0, ymax=13.2,
        xtick={0,0.1,...,0.5}, ytick=\empty,
        xticklabel style={/pgf/number format/.cd, fixed, fixed zerofill, precision=1},
        tick style={introink, line width=0.4pt}, major tick length=2pt,
        tick label style={font=\scriptsize, text=introink},
        xlabel={Alignment score {\scriptsize\color{black}(Frozen Teacher)}},
        ylabel={Density},
        label style={font=\footnotesize, text=introink},
        xlabel style={yshift=2pt}, ylabel style={yshift=2pt},
        clip=false,
    ]
        \addplot[draw=none, fill=introfill] coordinates {(0.0300,0.0000) (0.0300,0.0009) (0.0340,0.0013) (0.0380,0.0017) (0.0420,0.0021) (0.0460,0.0026) (0.0500,0.0031) (0.0540,0.0040) (0.0580,0.0051) (0.0620,0.0064) (0.0660,0.0082) (0.0700,0.0106) (0.0740,0.0137) (0.0780,0.0176) (0.0820,0.0231) (0.0860,0.0304) (0.0900,0.0397) (0.0940,0.0527) (0.0980,0.0705) (0.1020,0.0939) (0.1060,0.1237) (0.1100,0.1597) (0.1140,0.2023) (0.1180,0.2524) (0.1220,0.3090) (0.1260,0.3720) (0.1300,0.4432) (0.1340,0.5234) (0.1380,0.6138) (0.1420,0.7143) (0.1460,0.8237) (0.1500,0.9461) (0.1540,1.0916) (0.1580,1.2696) (0.1620,1.4775) (0.1660,1.7184) (0.1700,1.9946) (0.1740,2.2972) (0.1780,2.6198) (0.1820,2.9518) (0.1860,3.2893) (0.1900,3.6433) (0.1940,4.0071) (0.1980,4.3716) (0.2020,4.7416) (0.2060,5.1263) (0.2100,5.5308) (0.2140,5.9510) (0.2180,6.3827) (0.2220,6.8225) (0.2260,7.2643) (0.2300,7.6869) (0.2340,8.0795) (0.2380,8.4322) (0.2420,8.7242) (0.2460,8.9483) (0.2500,9.0912) (0.2540,9.1450) (0.2580,9.1134) (0.2620,9.0003) (0.2660,8.7897) (0.2700,8.4838) (0.2740,8.1101) (0.2780,7.6749) (0.2820,7.1891) (0.2860,6.6723) (0.2900,6.1322) (0.2940,5.5818) (0.2980,5.0252) (0.3020,4.4771) (0.3060,3.9556) (0.3100,3.4649) (0.3140,3.0089) (0.3180,2.5897) (0.3220,2.2105) (0.3260,1.8709) (0.3300,1.5697) (0.3340,1.3052) (0.3380,1.0765) (0.3420,0.8799) (0.3460,0.7109) (0.3500,0.5686) (0.3540,0.4527) (0.3580,0.3581) (0.3620,0.2812) (0.3660,0.2193) (0.3700,0.1708) (0.3740,0.1318) (0.3780,0.1000) (0.3820,0.0755) (0.3860,0.0566) (0.3900,0.0420) (0.3940,0.0311) (0.3980,0.0228) (0.4020,0.0169) (0.4060,0.0128) (0.4100,0.0095) (0.4140,0.0068) (0.4180,0.0047) (0.4220,0.0034) (0.4260,0.0025) (0.4300,0.0019) (0.4340,0.0015) (0.4380,0.0010) (0.4380,0.0000)};
        \addplot[introblue, line width=0.9pt] coordinates {(0.0300,0.0000) (0.0300,0.0009) (0.0340,0.0013) (0.0380,0.0017) (0.0420,0.0021) (0.0460,0.0026) (0.0500,0.0031) (0.0540,0.0040) (0.0580,0.0051) (0.0620,0.0064) (0.0660,0.0082) (0.0700,0.0106) (0.0740,0.0137) (0.0780,0.0176) (0.0820,0.0231) (0.0860,0.0304) (0.0900,0.0397) (0.0940,0.0527) (0.0980,0.0705) (0.1020,0.0939) (0.1060,0.1237) (0.1100,0.1597) (0.1140,0.2023) (0.1180,0.2524) (0.1220,0.3090) (0.1260,0.3720) (0.1300,0.4432) (0.1340,0.5234) (0.1380,0.6138) (0.1420,0.7143) (0.1460,0.8237) (0.1500,0.9461) (0.1540,1.0916) (0.1580,1.2696) (0.1620,1.4775) (0.1660,1.7184) (0.1700,1.9946) (0.1740,2.2972) (0.1780,2.6198) (0.1820,2.9518) (0.1860,3.2893) (0.1900,3.6433) (0.1940,4.0071) (0.1980,4.3716) (0.2020,4.7416) (0.2060,5.1263) (0.2100,5.5308) (0.2140,5.9510) (0.2180,6.3827) (0.2220,6.8225) (0.2260,7.2643) (0.2300,7.6869) (0.2340,8.0795) (0.2380,8.4322) (0.2420,8.7242) (0.2460,8.9483) (0.2500,9.0912) (0.2540,9.1450) (0.2580,9.1134) (0.2620,9.0003) (0.2660,8.7897) (0.2700,8.4838) (0.2740,8.1101) (0.2780,7.6749) (0.2820,7.1891) (0.2860,6.6723) (0.2900,6.1322) (0.2940,5.5818) (0.2980,5.0252) (0.3020,4.4771) (0.3060,3.9556) (0.3100,3.4649) (0.3140,3.0089) (0.3180,2.5897) (0.3220,2.2105) (0.3260,1.8709) (0.3300,1.5697) (0.3340,1.3052) (0.3380,1.0765) (0.3420,0.8799) (0.3460,0.7109) (0.3500,0.5686) (0.3540,0.4527) (0.3580,0.3581) (0.3620,0.2812) (0.3660,0.2193) (0.3700,0.1708) (0.3740,0.1318) (0.3780,0.1000) (0.3820,0.0755) (0.3860,0.0566) (0.3900,0.0420) (0.3940,0.0311) (0.3980,0.0228) (0.4020,0.0169) (0.4060,0.0128) (0.4100,0.0095) (0.4140,0.0068) (0.4180,0.0047) (0.4220,0.0034) (0.4260,0.0025) (0.4300,0.0019) (0.4340,0.0015) (0.4380,0.0010) (0.4380,0.0000)};
        \addplot[black!62, line width=0.95pt, domain=0.08:0.56, samples=193]
            {3.18*2/(1+exp(-(x-0.2501)/0.02985))};
        \node[font=\scriptsize, text=black!62, inner sep=1pt] at (axis cs:0.222,3.498) {$\boldsymbol{w}(s)$};
        \draw[black!62, densely dotted, line width=0.8pt]
            (axis cs:0.2501,0) -- (axis cs:0.2501,6.36) -- (axis cs:0.56,6.36);
        \draw[black!62, line width=0.5pt] (axis cs:0.56,0) -- (axis cs:0.56,7.3);
        \draw[black!62, line width=0.4pt] (axis cs:0.56,0) -- ([xshift=2pt]axis cs:0.56,0)
            node[right, font=\scriptsize, text=black!62, inner sep=1.5pt] {0};
        \draw[black!62, line width=0.4pt] (axis cs:0.56,3.18) -- ([xshift=2pt]axis cs:0.56,3.18)
            node[right, font=\scriptsize, text=black!62, inner sep=1.5pt] {1};
        \draw[black!62, line width=0.4pt] (axis cs:0.56,6.36) -- ([xshift=2pt]axis cs:0.56,6.36)
            node[right, font=\scriptsize, text=black!62, inner sep=1.5pt] {2};
        \node[font=\footnotesize, text=black!62, rotate=-90, anchor=south, inner sep=1pt] at ([xshift=7.5pt]axis cs:0.56,3.65)
            {{\small\ours} weight $w$};
        \draw[black!25, dashed, line width=0.8pt] (axis cs:0.2501,0) -- ({axis cs:0.2501,0} |- {rel axis cs:0,0.95});
        \node[font=\small\bfseries, text=introlowtext, anchor=base, inner sep=1pt]
            at ({axis cs:0.0850,0} |- {rel axis cs:0,0.985}) {$\leftarrow$ Distill only};
        \node[font=\scriptsize, text=introlowtext, anchor=base, inner sep=1pt, yshift=-9pt]
            at ({axis cs:0.0850,0} |- {rel axis cs:0,0.985}) {Misaligned pairs};
        \node[font=\small\bfseries, text=introhigh, anchor=base, inner sep=1pt]
            at ({axis cs:0.4050,0} |- {rel axis cs:0,0.985}) {Align and Distill $\rightarrow$};
        \node[font=\scriptsize, text=introhigh, anchor=base, inner sep=1pt, yshift=-9pt]
            at ({axis cs:0.4050,0} |- {rel axis cs:0,0.985}) {Well aligned pairs};
        \draw[introlow, line width=0.6pt] (axis cs:0.1697,0) -- (axis cs:0.1697,1.974);
        \node[inner sep=0pt, anchor=south] (lowimg) at (rel axis cs:0.197,0.4)
            {\includegraphics[height=2.1cm]{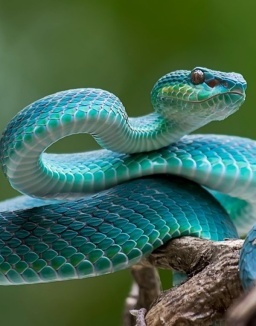}};
        \node[paircaption, text width=2.2cm] at ([yshift=-1.5pt]lowimg.south)
            {``Difference between the cold blooded and warm blooded animals''};
        \draw[leader, introlow] (axis cs:0.1697,1.974) |- ([yshift=-0.45cm]lowimg.east);
        \fill[introlow, draw=white, line width=0.6pt] (axis cs:0.1697,1.974) circle (2.1pt);
        \draw[introlow, fill=white, line width=0.7pt] (axis cs:0.1697,0.403) circle (1.5pt);
        \draw[introhigh, fill=white, line width=0.7pt] (axis cs:0.330,5.951) circle (1.5pt);
        \draw[introhigh, line width=0.6pt] (axis cs:0.330,0) -- (axis cs:0.330,1.57);
        \node[inner sep=0pt, anchor=south] (highimg) at (rel axis cs:0.803,0.52)
            {\includegraphics[height=1.5cm]{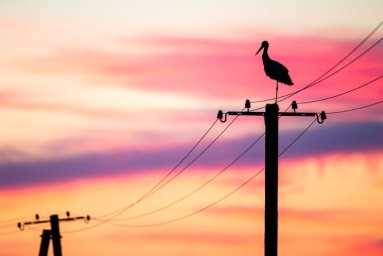}};
        \node[paircaption, text width=2.15cm] (highcap) at ([xshift=0.07cm, yshift=-0.36cm]highimg.south)
            {``A bird on a telegraph pole in front of a pink and purple sunset.''};
        \draw[leader, introhigh] (axis cs:0.330,1.57) -- ({axis cs:0.330,0} |- {highimg.south});
        \fill[introhigh, draw=white, line width=0.6pt] (axis cs:0.330,1.57) circle (2.1pt);
    \end{axis}
    \begin{axis}[
        at={(8.75cm,0cm)}, anchor=south west,
        scale only axis, width=4.5cm, height=4.4cm,
        axis lines=left,
        axis line style={-{Stealth[length=4pt, width=3pt]}, introink, line width=0.5pt},
        xmin=-0.55, xmax=4.7, ymin=40, ymax=63,
        ytick={45,50,...,60},
        xtick={0,1.25,2.9,4.15}, xticklabels={CLIP-KD,TIPSv2,CLIP-KD,TIPSv2},
        tick style={introink, line width=0.4pt}, major tick length=2pt,
        x tick style={draw=none},
        tick label style={font=\scriptsize, text=introink},
        ylabel={ImageNet zero-shot top-1 (\%)},
        ylabel style={font=\footnotesize, text=introink, yshift=-3pt},
        ymajorgrids, major grid style={black!11, line width=0.35pt},
        clip=false,
        legend style={at={(0.5,1.0)}, anchor=north, draw=none, fill=none, font=\scriptsize,
            legend columns=2, column sep=6pt, inner sep=1pt},
        legend image code/.code={\filldraw[#1] (0cm,-0.08cm) rectangle (0.22cm,0.12cm);},
    ]
        \addplot[ybar, bar width=0.36, bar shift=0pt, fill=introbarkd, draw=introbaredge, line width=0.45pt]
            coordinates {(-0.19,53.4) (1.06,45.5) (2.71,52.8) (3.96,48.1)};
        \addlegendentry{w/o {\footnotesize \ours}}
        \addplot[ybar, bar width=0.36, bar shift=0pt, fill=introbaraw, draw=introbaredge, line width=0.45pt]
            coordinates {(0.19,57.3) (1.44,49.1) (3.09,54.4) (4.34,51.4)};
        \addlegendentry{w/ {\footnotesize \ours}}
        \node[font=\scriptsize\bfseries, text=introbaraw, anchor=south, inner sep=1pt] at (axis cs:0.19,57.3) {+3.9};
        \node[font=\scriptsize\bfseries, text=introbaraw, anchor=south, inner sep=1pt] at (axis cs:1.44,49.1) {+3.6};
        \node[font=\scriptsize\bfseries, text=introbaraw, anchor=south, inner sep=1pt] at (axis cs:3.09,54.4) {+1.6};
        \node[font=\scriptsize\bfseries, text=introbaraw, anchor=south, inner sep=1pt] at (axis cs:4.34,51.4) {+3.3};
        \draw[intromuted, line width=0.4pt] ([yshift=-13pt]axis cs:-0.45,40) -- ([yshift=-13pt]axis cs:1.7,40);
        \draw[intromuted, line width=0.4pt] ([yshift=-13pt]axis cs:2.45,40) -- ([yshift=-13pt]axis cs:4.6,40);
        \node[font=\footnotesize, text=introink, anchor=north] at ([yshift=-14pt]axis cs:0.625,40) {CC12M};
        \node[font=\footnotesize, text=introink, anchor=north] at ([yshift=-14pt]axis cs:3.525,40) {DataComp-M};
    \end{axis}
    \end{tikzpicture}
    \vspace{-1.5em}
    \caption{\textbf{Motivation for Alignment-Aware Distillation (\ours).} \emph{Left:} CLIP distillation typically combines \emph{alignment-sensitive} objectives (e.g.\eliast{,} image-text contrastive loss) with \emph{teacher distillation} objectives (e.g.\eliast{,} feature distillation). \ours modulates supervision with a soft\eliast{-}gating weight (grey) derived from teacher alignment scores (blue): weak pairs retain distillation but receive less alignment-sensitive supervision, while well-aligned pairs receive both.
    \emph{Right:} \ours improves performance for both {\small CLIP-KD} and {\small TIPSv2} distillation on {\small CC12M} and {\small DataComp-\eliast{M}edium}.}
    \label{fig:intro_aw}
    \vspace{-1.5em}
\end{figure}
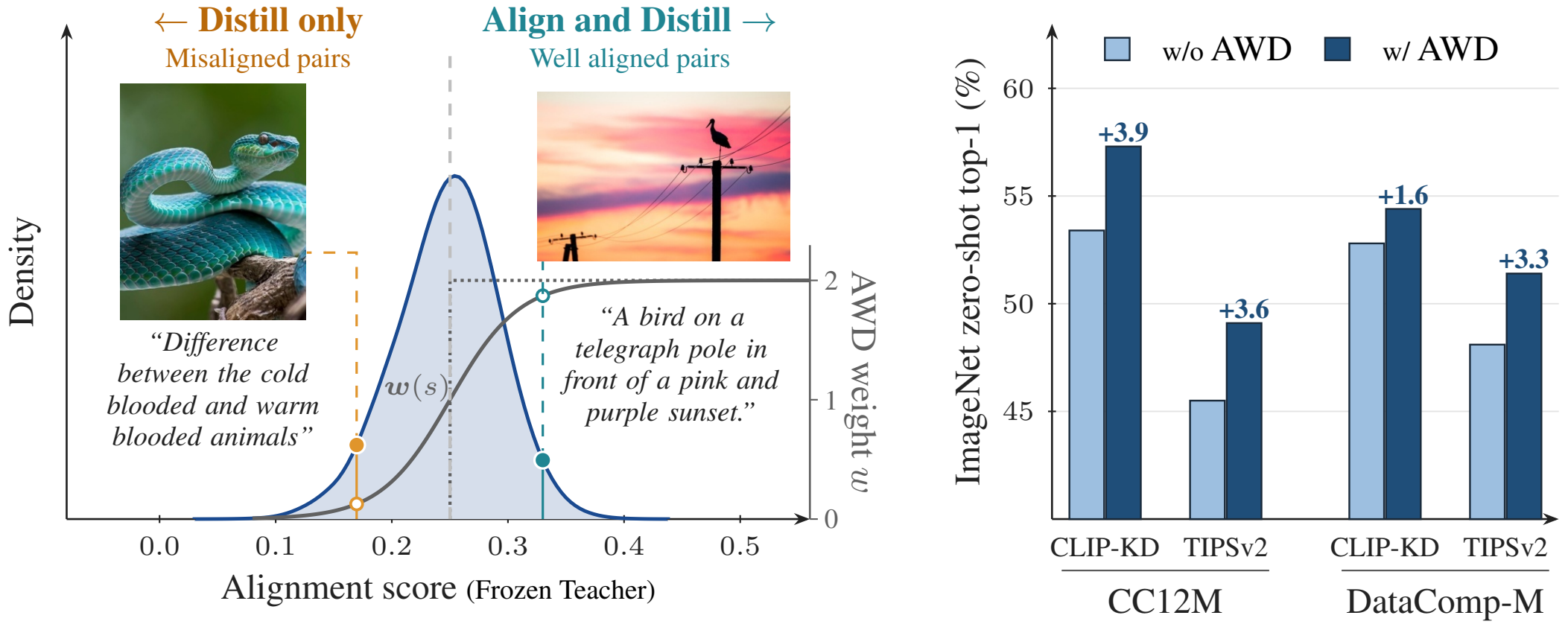

At the same time, large-scale vision-language pretraining has shown that the quality of image-text pairs is critical. Web-scale datasets contain many weakly related, noisy, or mismatched image-caption pairs\rebuttal{, as well as unusable ones, such as corrupted images or captions that describe nothing}. For example, as illustrated in \autoref{fig:intro_aw}, a caption may be semantically related to the depicted content while describing concepts only weakly grounded in the image itself. Such pairs can provide misleading supervision to the contrastive objective. A widely adopted remedy is to filter the training pool, leaving out misaligned samples according to an image-text alignment score produced by a pretrained model. Data curation studies have shown that retaining only strongly aligned pairs can outperform training on substantially larger unfiltered datasets~\citep{gadre2023datacomp}. This follows naturally in standard contrastive pretraining: image-text correspondence itself constitutes the main source of supervision, and poorly aligned pairs therefore directly corrupt the learning signal.

Whether the same principle should apply during vision-language distillation has been largely underexplored. Beyond the image-text contrastive objective, the student also receives complementary teacher supervision through feature distillation~\citep{romero2014fitnets}, relation distillation~\citep{DBLP:conf/cvpr/YangAHBYYDX24}, or prototype-based representation distillation~\citep{cao2026tipsv2}. Importantly, some of these signals do not depend on the quality of the image-text correspondence. For instance, in visual feature distillation, a strong visual teacher supervises the student from the image alone, irrespective of whether its associated caption is well aligned. This changes how a weakly aligned pair should be viewed: while poor image-text correspondence can make the pair unreliable for contrastive learning, each modality can still independently provide useful teacher representations for knowledge transfer.

An alternative to static hard filtering is adaptive data selection. {\small ACID}~\citep{DBLP:conf/cvpr/UdandaraoPNEATX25} improves distillation by  constructing batches according to teacher and student losses, favoring samples that help reduce the teacher-student gap. However, it remains a hard selection mechanism: a sample is either discarded, or used with the same contrastive and distillation objectives as any other selected sample. This mechanism therefore does not account for the fact that the same sample can provide poor supervision for image-text alignment while remaining informative for knowledge transfer. This motivates a different question from sample selection: rather than deciding \emph{which} samples to use, can we adapt \emph{how} each sample contributes to the different training objectives?

In this work, we address this question by introducing \emph{\textbf{A}lignment-a\textbf{W}are \textbf{D}istillation} (\ours), a simple soft-gating mechanism derived from the teacher's image-text similarity. Strongly aligned pairs receive stronger contrastive supervision, while the contrastive contribution of weakly aligned pairs is downweighted, shifting their relative contribution toward the teacher distillation signal. This allows weakly aligned pairs to remain useful for knowledge transfer without forcing the student to learn from unreliable image-text correspondences. \ours incurs \rebuttal{little to no} overhead, as the alignment score \rebuttal{comes from the teacher already used for distillation}.

We summarize our contributions as follows:
\begin{itemize}[topsep=3pt]
    \setlength{\itemsep}{0pt}

    \item We study how image-text alignment affects vision-language distillation and highlight a limitation of the commonly used hard sample filtering: pairs with unreliable contrastive supervision can nevertheless contain a useful distillation signal, which is ignored.

    \item We introduce \emph{Alignment-aWare Distillation} (\ours), a soft-gating mechanism using teacher image-text similarity to adapt per-sample contrastive supervision relative to distillation, with \rebuttal{little to no} overhead.

    \item Despite its simplicity, \ours consistently improves student models across pretraining datasets and distillation protocols, including {\small CC12M} and {\small D}ata{\small C}omp-{\small M}edium datasets, {\small CLIP-KD}~\citep{DBLP:conf/cvpr/YangAHBYYDX24} and {\small TIPSv2}~\citep{cao2026tipsv2} distillations, as well as when combined with {\small I-ACID} and {\small H-ACID} adaptive filtering~\citep{DBLP:conf/cvpr/UdandaraoPNEATX25}.
\end{itemize}
\section{Related \eliast{w}ork}
\label{sec:related}

\paragraph{Vision-language distillation.} Knowledge distillation is increasingly used to derive practical model families from large-scale vision-language models. Recent high-performing models such as PE-Core~\citep{bolya2025pe} and {\small TIPSv2}~\citep{cao2026tipsv2} directly pretrain their largest variants at scale and obtain smaller models through distillation. {\small TIPSv2}, for instance, distills its smaller variants from a frozen giant teacher using a training objective closely related to its pretraining recipe. Other works have specifically investigated how knowledge should be transferred between vision-language models. {\small TinyCLIP}~\citep{wu2023tinyclip} introduces affinity mimicking in order to transfer cross-modal relationships from a teacher, together with weight inheritance for efficient student initialization. {\small CLIP-KD}~\citep{DBLP:conf/cvpr/YangAHBYYDX24} systematically studies several forms of knowledge transfer for {\small CLIP}, including feature, relation, gradient, and contrastive distillation. Beyond the choice of distillation objective, {\small ACID}~\citep{DBLP:conf/cvpr/UdandaraoPNEATX25} studies the role of training data and proposes an online selection strategy that constructs batches according to teacher and student losses. These works improve either \emph{what} knowledge is transferred or \emph{which} samples are used for distillation. The role of alignment quality in determining how image-text contrastive and distillation supervision should be combined, however, remains largely unexplored.

\paragraph{Data curation for vision-language pretraining.} Large-scale vision-language models are typically trained on image-text pairs collected from the web, where captions can be weakly related, incomplete, or even entirely mismatched with their associated images. A common approach is therefore to curate training data using the similarity produced by a pretrained vision-language model. {{\small CLIP}-based} filtering has been used to construct large-scale datasets such as {\small LAION}~\citep{schuhmann2021laion,schuhmann2022laion}, while DataComp~\citep{gadre2023datacomp} systematically studies data curation under controlled compute budgets and demonstrates the effectiveness of retaining highly aligned image-text pairs. Data Filtering Networks (DFN)~\citep{fang2023dfn} further show that models can be trained specifically to identify high-quality data for contrastive pretraining. Such filtering is well motivated when image-text correspondence constitutes the main source of supervision. In the distillation setting, however, low-alignment pairs may still provide useful teacher supervision, motivating us to revisit whether such samples should be removed altogether.

\paragraph{Alignment-aware learning from noisy pairs.} Several works have explored pretraining using alignment quality as a continuous signal rather than a binary filtering criterion. {\small ALIP}~\citep{yang2023alip} \rebuttal{trains {\small CLIP} from scratch on raw and synthetic captions, and weights its contrastive losses by consistency and alignment scores computed by the model being trained, to balance the two caption sources.} Noise-Aware Captioning (NoC)~\citep{kang2023noise} uses CLIP-derived alignment levels as a conditioning signal to learn from noisy \eliast{w}eb-crawled image-text data. Related ideas have also appeared beyond representation pretraining: Coherence-Aware Diffusion (CAD)~\citep{dufour2024dont} conditions a diffusion model on the coherence of its conditioning signal, allowing samples with unreliable captions to remain useful rather than being discarded. \rebuttal{Closer to the contrastive objective itself, {\small CWCL}~\citep{srinivasa2023cwcl} replaces the binary positive/negative split by continuous similarity weights, {\small SoftCLIP}~\citep{gao2024softclip} softens the one-to-one targets with intra-modal similarities, and {\small NLIP}~\citep{huang2023nlip} regularizes each pair according to an estimated noise probability. These methods change the contrastive target, whereas we keep it and reweight the contribution of each pair.} These works show that alignment can be used as a graded training signal, but they use it to modulate a single pretraining or generation objective. We instead consider the distillation setting, where each sample is supervised by both its image-text correspondence and a \rebuttal{frozen} teacher model. We use teacher-derived alignment to \rebuttal{balance these two sources of supervision for each sample}, reducing the contribution of unreliable \rebuttal{captions} while preserving the distillation signal carried by the same sample.

\section{Alignment-\eliast{a}ware \eliast{v}ision-\eliast{l}anguage \eliast{d}istillation}
\label{sec:method}

We first review standard vision-language distillation (\autoref{sec:prelim_distillation}).
We then introduce our teacher-guided alignment weighting, which distinguishes
training objectives according to their dependence on the observed
image-text correspondence (\autoref{sec:alignment_weighting}). Finally, we
instantiate this principle in two distillation protocols based
on {\small CLIP-KD} and {\small TIPSv2} (\autoref{sec:aw_instantiations}).

\subsection{Preliminaries: \eliast{d}istilling \eliast{v}ision-\eliast{l}anguage \eliast{m}odels}
\label{sec:prelim_distillation}

Consider a mini-batch $\mathcal B=\{x_\ia\}_{\ia=1}^{B}$ of image-text pairs
$x_\ia = (\Image_\ia,\Text_\ia)$.
Let $\embedimg\ia^\stu,\embedtxt\ia^\stu$ and $\embedimg\ia^\tea,\embedtxt\ia^\tea$
denote normalized
post-projection image and text representations
{(i.e., after the output of both image and text encoders is projected onto the joint, multimodal space)},
as produced by the student ($\stu$) and teacher ($\tea$), respectively. The standard CLIP objective learns from the dataset-provided correspondence by treating $(\Image_\ia,\Text_\ia)$ as a positive pair.

For the student, the image-to-text $\probaimgtotxt\ia^\stu$ and text-to-image $\probatxttoimg\ia^\stu$ distributions of the contrastive loss terms over the mini-batch are
\begin{equation}
\begin{aligned}
\probaimgtotxt\ia^\stu(j)
&=
\frac{
\exp\left(
\embedimg\ia^\stu \cdot \embedtxt{j}^\stu / \tau
\right)
}{
\sum_{\ib=1}^{B}
\exp\left(
\embedimg\ia^\stu \cdot \embedtxt\ib^\stu / \tau
\right)
},\quad
\probatxttoimg\ia^\stu(j)
=
\frac{
\exp\left(
\embedtxt\ia^\stu \cdot \embedimg{j}^\stu / \tau
\right)
}{
\sum_{\ib=1}^{B}
\exp\left(
\embedtxt\ia^\stu \cdot \embedimg\ib^\stu / \tau
\right)
},
\end{aligned}
\end{equation}
where $\tau$ is the contrastive temperature. The image-text contrastive loss for the $i$-th pair (sample) is
\begin{equation}
\ell_{\mathrm{CLIP},\ia} =
-\frac{1}{2}
\left[
\log \probaimgtotxt\ia^\stu(i)
+
\log \probatxttoimg\ia^\stu(i)
\right].
\end{equation}

Vision-language distillation augments this image-text supervision with targets produced by a stronger teacher.
For instance, {\small CLIP-KD}~\citep{DBLP:conf/cvpr/YangAHBYYDX24}, which we use as a representative multi-objective formulation, combines the original {\small CLIP} objective with interactive contrastive learning ({\small ICL}), contrastive relational distillation ({\small CRD}), and feature distillation ({\small FD}):
\begin{equation}
\mathcal L_{\mathrm{CLIP\text{-}KD}} =
\frac{1}{B}
\sum_{\ia=1}^{B}
\left[
\ell_{\mathrm{CLIP},\ia}  +
\lambda_{\mathrm{ICL}}\ell_{\mathrm{ICL},\ia}  +
\lambda_{\mathrm{CRD}}\ell_{\mathrm{CRD},\ia}  +
\lambda_{\mathrm{FD}}\ell_{\mathrm{FD},\ia}
\right].
\end{equation}
These
additional distillation objectives transfer complementary forms of teacher knowledge. We provide their definitions when introducing our alignment-aware instantiation of {\small CLIP-KD} in~\autoref{sec:aw_instantiations}.

\subsection{Teacher-\eliast{g}uided \eliast{a}lignment \eliast{w}eighting}
\label{sec:alignment_weighting}

\paragraph{Alignment-sensitive supervision.}
{Web-scale data is inherently noisy. Positive correspondences defined by the dataset may thus be misaligned and cannot always be trusted.}
We call an objective \emph{alignment-sensitive} if it explicitly uses the given image-text pair as a hard target, i.e., treats the paired image and text as a positive match.
We denote the set of such objectives by $\mathcal A$. In contrast, $\mathcal T$ denotes teacher-target objectives whose supervision does not use the
image-text pair as a hard target.

This distinction allows us to modulate supervision according to pair reliability without suppressing useful teacher targets. Unlike sample filtering, which fully discards some sample supervision, or sample-level reweighting, which assign\eliast{s} a single, uniform weight to each sample and jointly operates on both types of supervision, we apply the alignment weight only to alignment-sensitive objectives. We define our general alignment-aware distillation objective as
\begin{equation}
\mathcal L^{\mathrm{\ours}}
=
\frac{1}{B}
\sum_{\ia=1}^{B}
\left[
w_\ia
\sum_{k\in\mathcal A}
\lambda_k\ell_{k,\ia}
+
\sum_{k\in\mathcal T}
\lambda_k\ell_{k,\ia}
\right].
\end{equation}
Thus, alignment determines \emph{how strongly the observed image-text
correspondence is trusted}, rather than whether the sample contributes to
distillation altogether.

\paragraph{Alignment score and soft\eliast{-}gating weight.}
We estimate pair alignment using the same vision-language teacher employed
for distillation. For each pair, we compute the cosine similarity between
its normalized teacher image and text representations $s_\ia
=
\embedimg\ia^\tea
\cdot
\embedtxt\ia^\tea
$.
To implement our soft-gating mechanism, this alignment score is converted via a sigmoid into a weight
\begin{equation}
w_\ia
=
2\sigma
\left(
\alpha\,\frac{s_\ia-\mu}{Q}
\right),
\end{equation}
where $\mu$ is the median of the alignment scores and $Q$ their quartile
deviation (half the interquartile range).
We apply this robust
standardization, $(s_\ia-\mu)/Q$, to make the teacher scores comparable across
corpora, which may have non-normal distributions, and the sharpness $\alpha\geq0$ sets how strongly the weight responds
to the score. The resulting weight satisfies $w_\ia\in(0,2)$, with $w_\ia=1$ when $s_\ia=\mu$, so
that the overall balance between alignment-sensitive and teacher-target
objectives is \rebuttal{approximately} preserved\footnote{\rebuttal{The mean weight over the corpus equals 1 exactly only for a symmetric score distribution, and we measure 0.99 on {\small CC12M} and 1.03 on {\small DataComp-M} throughout training.}}.
Low-alignment pairs are therefore attenuated while high-alignment pairs are
amplified.

The parameter $\alpha$ explicitly controls this transition: $\alpha=0$
gives uniform weights as then $w_\ia=1$, which effectively cancels alignment weighting,
whereas $\alpha\shortrightarrow\infty$ approaches a hard mask at $\mu$. We use
$\alpha=1$ in all other experiments and ablate the sensitivity of the method to
it in \eliast{\autoref{fig:aw_sharpness}}. Since the teacher representations are \rebuttal{generally} already \rebuttal{available during} distillation,
computing $s_\ia$ introduces no additional teacher forward pass.

\paragraph{Online calibration.}
Teacher similarity distributions can vary across training corpora and
teacher models (\autoref{fig:alignment_distribution_corpora}). Rather than
relying on dataset-specific thresholds, we estimate the center and scale of
the weighting function online. At training step $\step$, we compute the median $\hat\mu_\step$ and quartile deviation $\hat Q_\step$ of the
alignment scores in the batch and we maintain exponential moving averages
of both quantities,
\begin{equation}\label{eq:emadistrib}
\mu_\step
=
\beta\mu_{\step-1}
+
(1-\beta)\hat\mu_\step,
\qquad
Q_\step
=
\beta Q_{\step-1}
+
(1-\beta)\hat Q_\step,
\end{equation}
where the momentum is set to $\beta=0.99$
in all our experiments\rebuttal{, so that $\mu_\step$ and $Q_\step$ track the score statistics of the whole corpus rather than those of the current batch. A batch of well-aligned pairs therefore receives weights above 1, and a batch of poorly aligned pairs weights below 1}.

Together with the explicit sharpness $\alpha$, this separates the scale
of the observed teacher scores from the desired sharpness of the weighting
function.

\subsection{Instantiating \eliast{a}lignment-\eliast{a}ware \eliast{d}istillation}
\label{sec:aw_instantiations}

\paragraph{Multi-objective {\small CLIP} distillation.}
We first apply our formulation to {\small CLIP-KD}. Its {\small CLIP} and {\small ICL} objectives both explicitly treat a dataset-provided image-text pair as a positive target and are therefore alignment-sensitive. Specifically, {\small ICL} contrasts student image representations against teacher text representations, and vice versa, using a contrastive objective analogous to {\small CLIP}. More precisely, the image-to-text $\probaimgtotxt\ia^{\stutotea}$
and text-to-image
$\probatxttoimg\ia^{\stutotea}$
distributions are defined as
\begin{equation}
\begin{aligned}
\probaimgtotxt\ia^{\stutotea}(j)
&=
\frac{
\exp\left(
\embedimg\ia^\stu \cdot \embedtxt{j}^\tea/\tau^\prime
\right)
}{
\sum_{\ib=1}^{B}
\exp\left(
\embedimg\ia^\stu \cdot \embedtxt\ib^\tea/\tau^\prime
\right)
},\quad
\probatxttoimg\ia^{\stutotea}(j)
=
\frac{
\exp\left(
\embedtxt\ia^\stu \cdot \embedimg{j}^\tea/\tau^\prime
\right)
}{
\sum_{\ib=1}^{B}
\exp\left(
\embedtxt\ia^\stu \cdot \embedimg\ib^\tea/\tau^\prime
\right)
},
\end{aligned}
\end{equation}
where $\tau^\prime$ is a learnable temperature. Here and below, if the embedding sizes between teacher and student differ, a learnable linear projection head is first applied to student embeddings to match the teacher dimension, as in \citet{DBLP:conf/cvpr/YangAHBYYDX24}.
The {\small ICL} loss for the $i$-th pair (sample) is
\begin{equation}
\ell_{\mathrm{ICL},\ia} =
-\frac{1}{2}
\left[
\log \probaimgtotxt\ia^{\stutotea}(i)
+
\log \probatxttoimg\ia^{\stutotea}(i)
\right].
\end{equation}

Hence, despite involving teacher representations, {\small ICL} still assumes that the observed pair $j=i$ is a valid positive correspondence.

The contrastive relational distillation objective ({\small CRD}) behaves differently. Let
$\probaimgtotxt\ia^\tea$
and
$\probatxttoimg\ia^\tea$
denote the teacher cross-modal similarity
distributions. Its per-sample objective is
\begin{equation}
\ell_{\mathrm{CRD},\ia}
=
\frac{1}{2}
\left[
D_{\mathrm{KL}}
\left(
\probaimgtotxt\ia^\tea
\Vert
\probaimgtotxt\ia^\stu
\right)
+
D_{\mathrm{KL}}
\left(
\probatxttoimg\ia^\tea
\Vert
\probatxttoimg\ia^\stu
\right)
\right].
\end{equation}
Rather than enforcing the dataset-provided pair as a one-hot positive, {\small CRD}
transfers the teacher's full similarity distribution. A poorly aligned pair
can therefore receive low probability from the teacher without invalidating
the distillation target.

The feature distillation objective {\small FD} similarly provides targets independently of alignment, within each
modality. Let $\featimg\ia^\stu$ and $\featimg\ia^\tea$
denote
visual representations prior to projection onto the shared image--text space.
We use
\begin{equation}
\begin{aligned}
\ell_{\mathrm{FD},\ia}
={}&
d_{\mathrm{post}}
\left(
\embedimg\ia^\stu,
\embedimg\ia^\tea,
\right)
+
d_{\mathrm{post}}
\left(
\embedtxt\ia^\stu,
\embedtxt\ia^\tea,
\right)
+
d_{\mathrm{pre}}
\left(
\featimg\ia^\stu,
\featimg\ia^\tea
\right),
\end{aligned}
\end{equation}
where $d_{\mathrm{post}}$ is the cosine distance, and $d_{\mathrm{pre}}$ combines cosine and SmoothL1 distances following~\eliast{\citet{sariyildiz2024unic}}.

We consequently partition the {\small CLIP-KD} objectives as \scalebox{0.9}{$\mathcal A = \{\mathrm{CLIP},\mathrm{ICL}\}$} and \scalebox{0.9}{$\mathcal T =\{\mathrm{CRD},\mathrm{FD}\}$}, and
applying our alignment weighting thus yields
\begin{equation}\label{eq:awd_clipkd}
\mathcal L^{\mathrm{\ours}}_{\mathrm{CLIP\text{-}KD}}
=
\frac{1}{B}
\sum_{\ia=1}^{B}
\left[
w_\ia
\left(
\ell_{\mathrm{CLIP},\ia}
+
\lambda_{\mathrm{ICL}}\ell_{\mathrm{ICL},\ia}
\right)
+
\left(\lambda_{\mathrm{CRD}}\ell_{\mathrm{CRD},\ia}
+
\lambda_{\mathrm{FD}}\ell_{\mathrm{FD},\ia}
\right)\right].
\end{equation}

The contribution of poorly aligned pairs is hence reduced in objectives that treat them as positive correspondences, but preserved in those based on teacher-derived distribution and representation targets. We experimentally confirm this intuition in \autoref{sec:4_ablations}, where we validate the effectiveness of the proposed partition.

\paragraph{Hybrid contrastive–self-supervised distillation.}
{Next, we consider hybrid models that combine the CLIP objective with self-supervised, image-only losses~\citep{tschannen2025siglip,naeem2024silc,maninis2025tips}. These models are naturally suited for \ours, since much of their supervision does not depend on image-text alignment. Specifically, we study the recent TIPSv2~\citep{cao2026tipsv2}, whose student combines the image-text contrastive objective with {\small DINO}~\citep{caron2021emerging} and {\small iBOT}~\citep{zhou2022ibot} distillation targets from a large frozen teacher.
}
For {\small TIPSv2}, we therefore define \scalebox{0.9}{$\mathcal A =\{\mathrm{CLIP}\}$} and \scalebox{0.9}{$\mathcal T=\{\mathrm{DINO},\mathrm{iBOT}\}$}, and our alignment-aware objective becomes
\begin{equation}
\mathcal L^{\mathrm{\ours}}_{\mathrm{TIPSv2}}
=
\frac{1}{B}
\sum_{\ia=1}^{B}
\bigl[
w_\ia\ell_{\mathrm{CLIP},\ia}
+
\lambda_{\mathrm{DINO}}\mathcal \ell_{\mathrm{DINO},\ia}
+
\lambda_{\mathrm{iBOT}}\mathcal \ell_{\mathrm{iBOT},\ia}
\bigr].
\end{equation}
Alignment weighting therefore modifies only the image-text supervision
while preserving the visual teacher signal for every image. This provides
another instantiation of our {\small\ours} distillation principle. \rebuttal{Unlike {\small CLIP-KD}, {\small TIPSv2} distillation does not use the teacher's text encoder. Computing ${s_\ia = \embedimg\ia^\tea \cdot \embedtxt\ia^\tea}$ for {\small\ours} therefore induces a small overhead in this setting (about $+6\%$ in training time, see \autoref{sec:4_ablations}).}

\section{Experiments}
\label{sec:exp}

\paragraph{Experimental settings and baselines.} We use {\small CLIP-KD} as our primary distillation baseline. We compare against {\small I-ACID} and {\small H-ACID}, recent adaptive data-selection methods that select informative training pairs from super-batches using the teacher loss ({\small I-ACID}) or both teacher and student losses ({\small H-ACID}). We also compare to \emph{hard filtering}, which removes the tertile of pairs with the lowest teacher alignment scores. For each setting, we evaluate the effect of adding {\small\ours}. Last, we evaluate {\small\ours} on the distilled variants of {\small TIPSv2}, providing  an additional training setting beyond {\small CLIP-KD}. We provide more details on the baselines in \autoref{sup:baselines} of the Appendix.

\paragraph{Pretraining data and evaluation.} We train on two image-text corpora with complementary scale and alignment quality: 9M downloaded pairs from {\small CC12M}~\citep{cc12m} and 80M downloaded pairs from the 128M-pair uncurated {\small DataComp-Medium (DataComp-M)} pool~\citep{gadre2023datacomp}. {\small DataComp-M} is substantially noisier, with a lower mean teacher alignment score than {\small CC12M} ($0.20$ vs.\ $0.25$). On ImageNet-1k (IN-1k)~\citep{imagenet}, we evaluate zero-shot (ZS) classification, linear probing (LP), and weighted $k$-NN on frozen representations. We further assess robustness to distribution shift on ImageNet-V2 (IN-V2)~\citep{recht2019imagenet}\eliast{,} ImageNet-R (IN-R)~\citep{hendrycks2021many}, and ImageNet-Sketch (IN-S)~\eliast{\citep{wang2019learning}}, image-to-text (I2T) and text-to-image (T2I) retrieval on COCO~\citep{lin2014microsoft} and Flickr30k~\citep{young2014image}, and zero-shot transfer to nine fine-grained (FG) classification tasks. Complete evaluation protocols and fine-grained dataset details are provided in \autoref{sup:eval_benchmarks} of the Appendix.

\paragraph{Training details.} Across both settings, the student image and text encoders are initialized from scratch. All main experiments are trained for 50k steps at $224\times224$ resolution on 64 H100 GPUs with a global batch size of $16{,}384$ ($256$ per GPU), while ablation studies use 20k steps. We use AdamW with a peak learning rate of $5\times10^{-4}$, weight decay $0.2$, and a warmup--stable--drop schedule. For {\small CLIP-KD}, we train a ViT-B/16 student \rebuttal{(other student backbones are studied in \autoref{sec:appendix:students})} from a frozen {\small PE-Core-G14-448} teacher using {\small CLIP}, {\small ICL}, {\small CRD}, and {\small FD}, with $\lambda_{\mathrm{ICL}}=\lambda_{\mathrm{CRD}}=1$ and $\lambda_{\mathrm{FD}}=8$. For {\small TIPSv2}, we train a ViT-B/14 student using a frozen {\small TIPSv2-}g/14 visual teacher with the original {\small CLIP}, {\small DINO}, and {\small iBOT} objectives. The teacher text encoder is used only to compute alignment scores and is not distilled into the student text encoder following \eliast{the} {\small TIPSv2} distillation protocol. We use $\alpha=1$ and EMA momentum $\beta=0.99$ for {\small\ours} throughout. We give full implementation details in~\autoref{sup:implemetation_details} of the Appendix.

\begin{table}[t]
    \centering
    \caption{\textbf{Results for CLIP-KD distillation.}
    All students use the same ViT-B/16 architecture.
    Avg.\ $\Delta$ denotes the average performance difference with respect to CLIP-KD across all reported metrics.}
    \label{tab:cc12m_alignment_aware_imagenet}
    \setlength{\tabcolsep}{4pt}
    \resizebox{0.99\linewidth}{!}{
    \begin{NiceTabular}{@{\hspace{4pt}}c@{\hspace{5pt}} lcccccccccccc}

        \toprule
        &
        \multirow{3.2}{*}{\quad \textbf{Method}}
        & \multicolumn{3}{c}{ImageNet-1k}
        & \multicolumn{3}{c}{Distribution Shift}
        & \multicolumn{2}{c}{I2T retrieval}
        & \multicolumn{2}{c}{T2I retrieval}
        & \multirow{2}{*}{\shortstack{Fine-\\grained}}
        & \multirow{2}{*}{\textbf{Avg.\ $\Delta$}}\\

        \cmidrule(lr){3-5}
        \cmidrule(lr){6-8}
        \cmidrule(lr){9-10}
        \cmidrule(lr){11-12}

        &
        & {\small ZS} & {\small LP} & {\small \eliast{$k$-}NN}
        & {\small IN-V2} & {\small IN-R} & {\small IN-S}
        & {\small COCO} & {\small Flickr}
        & {\small COCO} & {\small Flickr}
        &
        & \\
        \midrule

        & Teacher: PE-Core-G14
        & 85.4 & 89.5 & 85.5
        & 80.2 & 96.5 & 76.5
        & 75.4 & 96.2 & 58.1 & 85.7
        & 85.1 & --\\

        \midrule

        \Block[fill=dataset_gray]{8-1}
        {\rotatebox[origin=c]{90}{\emph{CC12M}}}

        & CLIP-KD
        & 53.4 & 70.9 & 66.3
        & 45.6 & 65.2 & 41.4
        & 51.0 & 77.2 & 35.3 & 63.1
        & 51.6 & -- \\

        \oursrow
        & \quad + {\small \ours}
        & \textbf{57.3} & \textbf{73.1} & \textbf{68.5}
        & \textbf{49.5} & \textbf{69.8} & \textbf{44.7}
        & \textbf{54.7} & \textbf{80.6} & \textbf{38.8} & \textbf{67.6}
        & \textbf{55.3}
        & \textbf{+3.5} \\

        \cmidrule(lr){2-14}

        & \quad + Filtering
        & \textbf{51.4} & \textbf{69.1} & \textbf{63.5}
        & \textbf{44.0} & 64.1 & \textbf{41.3}
        & \textbf{49.7} & \textbf{75.3} & 34.1 & \textbf{62.3}
        & \textbf{50.5}
        & $-$1.4 \\

        \oursrow
        & \quad  + Filtering + {\small \ours}
        & 51.0 & 68.7 & 63.1
        & 43.6 & \textbf{64.2} & 40.9
        & 49.5 & 73.6 & \textbf{34.5} & 62.0
        & 50.4
        & $-$1.8 \\

        \cmidrule(lr){2-14}

        & \quad + I-ACID
        & 55.3 & 72.0 & 67.3
        & 47.6 & 67.6 & 43.3
        & 54.0 & 76.8 & 37.0 & 65.1
        & 52.3
        & +1.6 \\

        \oursrow
        & \quad + I-ACID + {\small \ours}
        & \textbf{57.9} & \textbf{73.6} & \textbf{69.0}
        & \textbf{50.0} & \textbf{71.1} & \textbf{45.8}
        & \textbf{55.6} & \textbf{80.5} & \textbf{39.0} & \textbf{67.9}
        & \textbf{55.2}
        & \textbf{+4.1} \\

        \cmidrule(lr){2-14}

        & \quad + H-ACID
        & 53.9 & 71.2 & 66.3
        & 47.0 & 66.3 & 41.8
        & 51.8 & 76.9 & 36.0 & 63.7
        & 51.2
        & +0.5 \\

        \oursrow
        & \quad + H-ACID + {\small \ours}
        & \textbf{55.8} & \textbf{72.2} & \textbf{67.2}
        & \textbf{48.7} & \textbf{68.1} & \textbf{43.3}
        & \textbf{53.5} & \textbf{80.1} & \textbf{37.9} & \textbf{66.3}
        & \textbf{53.5}
        & \textbf{+2.3} \\

        \midrule

        \Block[fill=dataset_gray]{8-1}
        {\rotatebox[origin=c]{90}{\emph{DataComp-M}}}

        & CLIP-KD
        & 52.8 & 74.0 & 68.1
        & 45.8 & 62.6 & 41.1
        & 46.6 & 71.5 & 30.4 & 55.1
        & 56.0
        & -- \\

        \oursrow
        & \quad + {\small \ours}
        & \textbf{54.4} & \textbf{74.2} & \textbf{68.9}
        & \textbf{47.2} & \textbf{64.9} & \textbf{42.3}
        & \textbf{47.4} & \textbf{71.6} & \textbf{31.3} & \textbf{57.0}
        & \textbf{57.2}
        & \textbf{+1.1} \\

        \cmidrule(lr){2-14}

        & \quad + Filtering
        & 55.1 & 74.2 & 69.0
        & 47.3 & 65.8 & 43.2
        & 46.4 & \textbf{74.2} & 30.6 & 55.7
        & 58.3
        & +1.4 \\

        \oursrow
        & \quad + Filtering + {\small \ours}
        & \textbf{55.7} & \textbf{74.5} & \textbf{69.3}
        & \textbf{48.5} & \textbf{66.6} & \textbf{44.3}
        & \textbf{47.6} & 72.3 & \textbf{31.2} & \textbf{57.1}
        & \textbf{59.1} & \textbf{+2.0} \\

        \cmidrule(lr){2-14}

        & \quad + I-ACID
        & 55.1 & 74.4 & 69.1
        & 47.9 & 66.7 & 43.2
        & 47.1 & 71.7 & 30.9 & 56.1
        & 58.7
        & +1.5 \\

        \oursrow
        & \quad + I-ACID + {\small \ours}
        & \textbf{56.5} & \textbf{74.7} & \textbf{69.5}
        & \textbf{48.9} & \textbf{67.5} & \textbf{44.6}
        & \textbf{47.9} & \textbf{73.5} & \textbf{32.6} & \textbf{57.1}
        & \textbf{60.1}
        & \textbf{+2.6} \\

        \cmidrule(lr){2-14}

        & \quad + H-ACID
        & 54.9 & 74.9 & \textbf{69.7}
        & 47.6 & 65.2 & 43.0
        & \textbf{47.5} & 72.9 & 32.2 & 57.7
        & 58.2
        & +1.8 \\

        \oursrow
        & \quad + H-ACID + {\small \ours}
        & \textbf{55.5} & \textbf{75.0} & \textbf{69.7}
        & \textbf{48.2} & \textbf{66.2} & \textbf{43.4}
        & 47.4 & \textbf{76.1} & \textbf{32.5} & \textbf{58.5}
        & \textbf{58.7}
        & \textbf{+2.5} \\

        \bottomrule
    \end{NiceTabular}
    }
\end{table}

\subsection{Alignment-aware distillation improves downstream performance}

\paragraph{Main results.} We first evaluate the direct effect of {\small\ours} on the standard {\small CLIP-KD} objective. As reported in \autoref{tab:cc12m_alignment_aware_imagenet}, {\small\ours} improves every reported metric on both pretraining corpora. On {\small CC12M}, the average gain reaches $+3.5$ points: ImageNet-1k zero-shot accuracy increases by $+3.9$ points,
the fine-grained average by $+3.7$,
with gains of up to $+4.6$ points on ImageNet-R and $+4.5$ points on Flickr30k text-to-image retrieval. On the larger and noisier {\small DataComp-M} corpus, the improvements are smaller but remain consistent, with an average gain of $+1.1$ points \rebuttal{(standard deviation over seeds of $0.12$ pts, see \autoref{sec:appendix:seeds})}, including  a rise by $+1.6$ point
on ImageNet-1k zero-shot and $+1.2$
on fine-grained recognition.
These results suggest that adjusting
unreliable alignment-sensitive supervision while preserving alignment-insensitive objectives improves the learned representation across substantially different downstream evaluations.

The benefit of {\small\ours} also remains when combined with adaptive data selection. {\small I-ACID} and {\small H-ACID} already improve over {\small CLIP-KD} by selecting informative training pairs, but {\small\ours} provides additional gains on top of both methods. On {\small CC12M}, {\small I-ACID} improves the baseline by $+1.6$ points and {\small H-ACID} by $+0.5$, and adding {\small\ours} raises these gains to $+4.1$ and $+2.3$, respectively. The same complementarity holds on {\small DataComp-M}, where the gains increase from $+1.5$ to $+2.6$ for {\small I-ACID} and from $+1.8$ to $+2.5$ for {\small H-ACID}. These results are particularly important because the two mechanisms act at different levels: {\small ACID} decides which pairs are most useful for the optimization process, whereas {\small\ours} modulates how strongly the selected pairs contribute to the alignment-sensitive objectives.

We finally compare {\small\ours} with hard filtering, which directly alters the pretraining corpus. We can see that it has a corpus-dependent effect: removing the lowest-alignment pairs degrades {\small CLIP-KD} on {\small CC12M} ($-1.4$ points on average) but improves it on {\small DataComp-M} ($+1.4$). It illustrates that filtering is not always a safe strategy.
The interaction of this curation principle with {\small\ours} differs across corpora. On {\small CC12M}, adding {\small\ours} after filtering slightly decreases the average by $0.4$ points, whereas on {\small DataComp-M} it provides an additional $+0.6$ points.

\paragraph{Generalization to TIPSv2 distillation.}

\begin{wraptable}{r}{0.6\linewidth}
    \vspace{0em}
    \centering
    \caption{\textbf{Results for TIPSv2 distillation.}
    TIPSv2-b/14 students trained with and without \ours.
    Avg.\ $\Delta$ is computed with respect to TIPSv2-b/14 without \ours.}
    \vspace{-0.5em}
    \label{tab:tipsv2}

    \setlength{\tabcolsep}{3pt}
    \resizebox{\linewidth}{!}{
    \begin{NiceTabular}{@{\hspace{3pt}}c@{\hspace{4pt}}lcccccccc}
        \toprule
        &
        \multirow{2}{*}{\textbf{Method}}
        & \multicolumn{3}{c}{IN-1k}
        & \multirow{2}{*}{\shortstack{Dist.\\shift}}
        & \multirow{2}{*}{\shortstack{I2T}}
        & \multirow{2}{*}{\shortstack{T2I}}
        & \multirow{2}{*}{\shortstack{FG}}
        & \multirow{2}{*}{\textbf{Avg.\ $\Delta$}} \\

        \cmidrule(lr){3-5}

        &
        & {\small ZS} & {\small LP} & {\small \eliast{$k$-}NN}
        & & & & & \\
        \midrule

        & {\small TIPSv2-g/14}
        & 78.0 & 86.8 & 83.6
        & 77.2 & 77.9 & 63.4 & 71.4 & -- \\

        \midrule

        \Block[fill=dataset_gray]{2-1}
        {\rotatebox[origin=c]{90}{\scriptsize\emph{CC12M}}}

        & \datasetrow {\small TIPSv2-b/14}
        & 45.5 & 76.1 & 73.6
        & 46.8 & 59.0 & 43.1 & 37.8 & -- \\

        \oursrow
        & \datasetrow \quad + {\small\ours}
        & \textbf{49.1} & \textbf{77.8} & \textbf{75.3}
        & \textbf{50.2}
        & \textbf{62.9} & \textbf{47.4} & \textbf{41.4}
        & \textbf{+3.2} \\

        \midrule

        \Block[fill=dataset_gray]{2-1}
        {\rotatebox[origin=c]{90}{\scriptsize\emph{DC-M}}}

        & \datasetrow  {\small TIPSv2-b/14}
        & 48.1 & \textbf{76.1} & 68.4
        & 46.7 & 52.6 & 36.5 & 48.9 & -- \\

        \oursrow
        & \datasetrow \quad + {\small\ours}
        & \textbf{51.4} & 74.0 & \textbf{70.4}
        & \textbf{50.7}
        & \textbf{56.1} & \textbf{39.6} & \textbf{53.6}
        & \textbf{+2.6} \\

        \bottomrule
    \end{NiceTabular}
    }
    \vspace{-0.5em}
\end{wraptable}

We next test whether {\small\ours} transfers beyond the {\small CLIP-KD} objective to the substantially different {\small TIPSv2} distillation setting. Unlike {\small CLIP-KD}, {\small TIPSv2} combines the {\small CLIP} contrastive objective with visual distillation through the {\small DINO} and {\small iBOT} objectives, which supervise the student visual encoder using the frozen {\small TIPSv2-g/14} visual encoder as teacher.
This provides an alternative
setting in which {\small\ours} acts only on the alignment-sensitive {\small CLIP} term, leaving the visual distillation objectives unchanged. As shown in \autoref{tab:tipsv2}, which averages results for some evaluation datasets for space reasons, {\small\ours} yields broad improvements on both corpora. On {\small CC12M}, it improves every reported metric and increases the average performance by $+3.2$ points. The gain on ImageNet-1k zero-shot accuracy is $+3.6$ pts, extending to distribution shift ($+3.4$), fine-grained recognition ($+3.6$), image-to-text retrieval ($+3.9$), and text-to-image retrieval ($+4.3$). On {\small DataComp-M}, {\small\ours} provides a similar $+2.6$-point average gain, including improvements of $+3.3$ in zero-shot accuracy, $+4.0$ under distribution shift, and $+4.7$ on fine-grained recognition. The only exception is linear probing, which loses $-2.1$ points
while the remaining metrics improve. These results show that the benefit of alignment-aware supervision is not tied to the specific losses or student architecture used by {\small CLIP-KD}, but extends to a distinct training recipe combining cross-modal contrastive learning with visual self-distillation.

\begin{wraptable}{r}{0.6\linewidth}
    \centering
    \vspace{-1.3em}
    \caption{\textbf{Recaptioning on {\small DataComp-M}.} Impact of \ours on synthetic captions generated by {\small Qwen3-VL-4B-Instruct}. Avg.\ $\Delta$ is the mean difference to {\small CLIP-KD} on the original captions.}
    \vspace{-0.5em}
    \label{tab:reacaption}
    \setlength{\tabcolsep}{4pt}
    \resizebox{0.99\linewidth}{!}{
    \begin{NiceTabular}{@{\hspace{0pt}}c@{\hspace{5pt}}l@{\hspace{8pt}}cccccc}

        \toprule
        &
        \textbf{Method}
        & \shortstack{IN-1k}
        & \shortstack{DS}
        & \shortstack{I2T}
        & \shortstack{T2I}
        & \shortstack{FG}
        & \textbf{Avg.\ $\Delta$} \\

        \midrule

        & CLIP-KD
        & 65.0 & 49.8 & 59.1 & 42.8 & 56.0 & -- \\

        \cmidrule(lr){2-8}

        & \quad + Recap.
        & 67.7 & 53.5 & 73.7 & 57.0 & 55.2 & +6.9 \\

        \oursrow
        & \quad + Recap. + {\small \ours}
        & \textbf{68.5} & \textbf{55.1} & \textbf{74.2} & \textbf{57.7} & \textbf{56.6} & \textbf{+7.9} \\

        \bottomrule
    \end{NiceTabular}
    }
    \vspace{-0.5em}
\end{wraptable}

\paragraph{Recaptioning.} We further evaluate \ours on {\small DataComp-M} after replacing the original captions with synthetic ones generated by {\small Qwen3-VL-4B-Instruct}. As shown in \autoref{tab:reacaption}, recaptioning alone substantially improves {\small CLIP-KD}, yielding an average gain of $+6.9$ points over the original corpus. Importantly, \ours remains beneficial after this strong data-level intervention: it further improves every reported evaluation group, including distribution shifts ($+1.6$ pts), fine-grained recognition ($+1.4$), and average performance over zero-shot, linear probe and $k$-NN evaluation on ImageNet-1k ($+0.7$). \rebuttal{Since the recaptioned runs with and without {\small\ours} use the same synthetic captions, what the captioner saw during its own pretraining affects them equally and cannot explain this gain.} Overall, adding \ours increases the gain from $+6.9$ to $+7.9$, showing that alignment weighting remains complementary to recaptioning even after image-text alignment has been substantially improved.

Taken together, these results support using {\small\ours} as a practical default for vision-language distillation: it provides strong gains across diverse settings, remains effective alongside stronger selection and data-improvement strategies, and adds \rebuttal{little to no} computational overhead.

\subsection{Ablation studies}
\label{sec:4_ablations}

\paragraph{Which objectives for alignment weighting?} In \autoref{tab:aw_gate}, we study which components of the distillation objectives should receive the alignment weight. Applying {\small\ours} to the {\small CLIP} loss already improves over {\small CLIP-KD}, and extending it to {\small ICL} (our approach) yields the best performance\rebuttal{, with an average gain of $+2.6$ points over all reported metrics, against $+2.1$ for the {\small CLIP} loss alone}. In contrast, weighting {\small CRD} and {\small FD} as well, i.e., applying the alignment weight to the entire objective, reduces performance \rebuttal{($+1.4$ on average, below our approach on every metric)}. This ablation directly motivates our design choice: {\small\ours} is applied to all and only the alignment-sensitive terms ({\small CLIP} and {\small ICL}), whose supervision depends on image-text alignment, while the distillation terms ({\small CRD} and {\small FD}) remain unweighted and can still transfer useful teacher supervision from poorly aligned pairs.

\begin{table}[t]
    \centering
    \caption{\textbf{Ablation of the weighted objectives.} \rebuttal{{\small CLIP-KD} students trained on {\small CC12M} for 20k steps, with the alignment weight applied to the objectives marked with $\checkmark$. Avg.\ $\Delta$ denotes the average performance difference with respect to {\small CLIP-KD} across all reported metrics.}}
    \vspace{-0.5em}
    \label{tab:aw_gate}
    \setlength{\tabcolsep}{4pt}
    \resizebox{0.85\linewidth}{!}{
    \begin{tabular}{l@{~}cccccc*{6}{>{\color{rebuttal_color}}c}}
        \toprule
        \multirow{2}{*}{\textbf{Loss objective}}
        & \multicolumn{4}{c}{\rebuttal{Weighted objectives}}
        & \multicolumn{3}{c}{ImageNet-1k}
        & \multirow{2}{*}{\rebuttal{\shortstack{Dist.\\shift}}}
        & \multirow{2}{*}{\rebuttal{I2T}}
        & \multirow{2}{*}{\rebuttal{T2I}}
        & \multirow{2}{*}{\rebuttal{\shortstack{Fine-\\grained}}}
        & \multirow{2}{*}{\rebuttal{\textbf{Avg.\ $\Delta$}}} \\
        \cmidrule(lr){2-5}
        \cmidrule(lr){6-8}
        & {\small CLIP} & {\small ICL} & {\small CRD} & {\small FD}
        & {\small ZS} & {\small LP} & {\small $k$-NN}
        & & & & & \\
        \midrule
        CLIP-KD
        & & & &
        & 48.3 & 68.2 & 62.6 & 45.4 & 59.4 & 45.0 & 47.1 & -- \\[1mm]
        \quad + CLIP weight
        & $\checkmark$ & $\times$ & $\times$ & $\times$
        & 50.1 & 69.5 & 64.1 & 47.1 & 62.9 & 47.0 & 49.2 & +2.1 \\
        \oursrow
        \quad + {\small \ours} weight
        & $\checkmark$ & $\checkmark$ & $\times$ & $\times$
        & \textbf{51.0} & \textbf{69.6} & \textbf{64.3} & \textbf{47.7} & \textbf{63.4} & \textbf{47.7} & \textbf{49.8} & \textbf{+2.6} \\
        \quad + uniform weight
        & $\checkmark$ & $\checkmark$ & $\checkmark$ & $\checkmark$
        & 49.3 & 68.7 & 63.3 & 46.7 & 61.5 & 46.8 & 48.2 & +1.4 \\
        \bottomrule
    \end{tabular}
    }
    \vspace{-0.5em}
\end{table}

\paragraph{Online alignment scoring.} In our default implementation, alignment scores are computed directly from the teacher forward pass used for distillation, on the $224$-resolution training views, rather than from embeddings precomputed at the teacher's native $448$ resolution. The corresponding calibration statistics are estimated online (\autoref{eq:emadistrib}), removing the need for an additional dataset pass. Despite these approximations, online scoring performs on par with the offline reference: IN-1k zero-shot accuracy is identical ($51.0$), while linear probing is $69.7$ vs\eliast{.}\ $69.6$. We further analyze the agreement between online and offline alignment scores in \autoref{sec:appendix:online_scoring}. These results show that {\small\ours} can be implemented entirely within the standard distillation forward pass without sacrificing efficiency.

\begin{figure}[t]
    \centering
    \begin{minipage}[b]{0.425\linewidth}
    \vspace{0pt}
    \centering
    \definecolor{awdark}{HTML}{1F4E79}\definecolor{kdlight}{HTML}{9DBFE0}\definecolor{awedge}{HTML}{1A2A3A}
    \definecolor{awink}{HTML}{222222}\definecolor{awmuted}{HTML}{555555}
    \begin{tikzpicture}[
        gain/.style={font=\scriptsize, text=awink, fill=white, inner sep=0.6pt, anchor=west},
        gainarrow/.style={-{Stealth[length=2.5pt, width=2pt]}, awink, line width=0.4pt, shorten <=2.6pt, shorten >=2.6pt},
    ]
    \begin{axis}[
        width=1.08\linewidth, height=0.95\linewidth,
        axis lines=left,
        axis line style={-{Stealth[length=4pt, width=3pt]}, awink, line width=0.5pt},
        xmin=-0.1, xmax=1.12, ymin=14.7, ymax=41.8,
        xtick={0,0.25,0.5,0.75,0.875,1},
        xticklabels={0,25,50,75,87.5,100},
        ytick={15,20,...,40},
        tick style={awink, line width=0.4pt}, major tick length=2pt,
        tick label style={font=\scriptsize, text=awink},
        x tick label style={inner xsep=0pt},
        xlabel={Noisy captions fraction $\rho$ (\%)},
        ylabel={ImageNet zero-shot top-1 (\%)},
        label style={font=\footnotesize, text=awink},
        xlabel style={yshift=2pt},
        ylabel style={yshift=-3pt},
        grid=major, major grid style={black!11, line width=0.35pt},
        clip=false,
        legend style={at={(0.98,0.98)}, anchor=north east, draw=none, fill=none, font=\scriptsize,
            row sep=-1pt, inner sep=1pt},
        legend cell align=left,
    ]
        \draw[awmuted, densely dotted, line width=0.4pt] (axis cs:0.5,14.7) -- (axis cs:0.5,41.8);
        \node[font=\scriptsize\itshape, text=awmuted, anchor=south east, inner sep=1pt] at (axis cs:0.5,14.95) {pool distribution};
        \addplot[awmuted, dashed, line width=0.5pt, forget plot]
            coordinates {(0,37.33) (0.25,34.51) (0.5,30.80) (0.75,25.11) (0.875,21.96) (1,17.70)};
        \addplot[awmuted, dashed, line width=0.5pt, forget plot]
            coordinates {(0,39.04) (0.25,36.69) (0.5,32.89) (0.75,27.69) (0.875,23.40) (1,17.76)};
        \draw[gainarrow] (axis cs:0,37.33) -- (axis cs:0,39.04);
        \draw[gainarrow] (axis cs:0.25,34.51) -- (axis cs:0.25,36.69);
        \draw[gainarrow] (axis cs:0.5,30.80) -- (axis cs:0.5,32.89);
        \draw[gainarrow] (axis cs:0.75,25.11) -- (axis cs:0.75,27.69);
        \draw[gainarrow] (axis cs:0.875,21.96) -- (axis cs:0.875,23.40);
        \addplot[only marks, mark=*, mark size=2.2pt, mark options={fill=kdlight, draw=awedge, line width=0.45pt}]
            coordinates {(0,37.33) (0.25,34.51) (0.5,30.80) (0.75,25.11) (0.875,21.96) (1,17.70)};
        \addlegendentry{CLIP-KD}
        \addplot[only marks, mark=*, mark size=2.2pt, mark options={fill=awdark, draw=awedge, line width=0.45pt}]
            coordinates {(0,39.04) (0.25,36.69) (0.5,32.89) (0.75,27.69) (0.875,23.40) (1,17.76)};
        \addlegendentry{CLIP-KD + \ours (ours)}
        \node[gain] at ([xshift=1.5pt]axis cs:0,38.185) {$+$1.7};
        \node[gain] at ([xshift=1.5pt]axis cs:0.25,35.600) {$+$2.2};
        \node[gain] at ([xshift=1.5pt]axis cs:0.5,31.845) {$+$2.1};
        \node[gain] at ([xshift=1.5pt]axis cs:0.75,26.400) {$+$2.6};
        \node[gain] at ([xshift=1.5pt]axis cs:0.875,22.680) {$+$1.4};
        \node[gain] at ([xshift=3pt]axis cs:1,17.73) {$+$0.1};
    \end{axis}
    \end{tikzpicture}
    \vspace{-1.6em}
    \captionof{figure}{\textbf{\ours vs.\ corpus alignment quality.}
    IN-1k zero-shot accuracy on DataComp-M subsets with varying fractions of noisy captions.}
    \vspace{-1em}
    \label{fig:aw_vs_alignment_quality}
\end{minipage}
    \hspace{2em}
    \begin{minipage}[b]{0.425\linewidth}
    \vspace{0pt}
    \centering
    \definecolor{awdark}{HTML}{1F4E79}\definecolor{awedge}{HTML}{1A2A3A}
    \definecolor{awink}{HTML}{222222}\definecolor{awmuted}{HTML}{555555}
    \begin{tikzpicture}[
        val/.style={font=\scriptsize, text=awink, inner sep=1pt, anchor=south},
        note/.style={font=\scriptsize, text=awmuted, inner sep=1pt},
    ]
    \begin{axis}[
        width=1.08\linewidth, height=0.95\linewidth,
        xmode=log,
        axis lines=left,
        axis line style={-{Stealth[length=4pt, width=3pt]}, awink, line width=0.5pt},
        xmin=0.19, xmax=52, ymin=47.4, ymax=52.3,
        xtick={0.25,0.5,1,2,4,10,40},
        xticklabels={0.25,0.5,1,2,4,10,$\infty$},
        minor xtick={}, ytick={48,49,...,52},
        tick style={awink, line width=0.4pt}, major tick length=2pt,
        tick label style={font=\scriptsize, text=awink},
        xlabel={Sharpness $\alpha$},
        ylabel={ImageNet zero-shot top-1 (\%)},
        label style={font=\footnotesize, text=awink},
        xlabel style={yshift=2pt},
        ylabel style={yshift=-3pt},
        grid=major, major grid style={black!11, line width=0.35pt},
        clip=false,
        legend style={at={(0.98,0.24)}, anchor=south east, draw=none, fill=none, font=\scriptsize,
            row sep=-1pt, inner sep=1pt},
        legend cell align=left,
    ]
        \draw[awmuted, densely dotted, line width=0.4pt] (axis cs:1,47.4) -- (axis cs:1,52.3);
        \node[note, font=\scriptsize\itshape, anchor=south west] at (axis cs:1,47.45) {$\alpha = 1$ (ours)};
        \node[note, anchor=north west] at (rel axis cs:0.02,0.985) {$\leftarrow$ uniform};
        \node[note, anchor=north east] at (rel axis cs:0.98,0.985) {hard mask ($\alpha \to \infty$)};
        \addplot[awmuted, dashed, line width=0.5pt] coordinates {(0.19,48.3) (52,48.3)};
        \addlegendentry{CLIP-KD}
        \node[note, font=\scriptsize, anchor=south west] at (axis cs:0.2,48.33) {48.3};
        \addplot[awdark, line width=0.8pt, mark=*, mark size=2.2pt, mark options={fill=awdark, draw=awedge, line width=0.45pt}]
            coordinates {(0.25,49.7) (0.5,51.1) (1,51.0) (2,51.4) (4,51.3) (10,51.0) (40,51.0)};
        \addlegendentry{CLIP-KD + \ours}
        \node[val, anchor=north] at ([yshift=-2.8pt]axis cs:0.25,49.7) {49.7};
        \node[val] at ([yshift=2.8pt]axis cs:0.5,51.1) {51.1};
        \node[val] at ([yshift=2.8pt]axis cs:1,51.0) {51.0};
        \node[val] at ([yshift=2.8pt]axis cs:2,51.4) {51.4};
        \node[val] at ([yshift=2.8pt]axis cs:4,51.3) {51.3};
        \node[val] at ([yshift=2.8pt]axis cs:10,51.0) {51.0};
        \node[val] at ([yshift=2.8pt]axis cs:40,51.0) {51.0};
        \draw[awink, line width=0.5pt] ([xshift=-1.2pt]axis cs:20,47.4) ++(-1pt,-2.5pt) -- ++(2pt,5pt);
        \draw[awink, line width=0.5pt] ([xshift=1.2pt]axis cs:20,47.4) ++(-1pt,-2.5pt) -- ++(2pt,5pt);
    \end{axis}
    \end{tikzpicture}
    \vspace{-0.5em}
    \captionof{figure}{\textbf{Sensitivity to the sharpness $\alpha$.}
    ImageNet-1k zero-shot accuracy of {\small CLIP-KD + \ours} on {\small CC12M} against $\alpha$. The dashed line is {\small CLIP-KD} without {\small\ours} ($\alpha=0$).}
    \vspace{-1em}
    \label{fig:aw_sharpness}
\end{minipage}
\end{figure}

\paragraph{Effect of corpus alignment quality.} Our previous results compare two pretraining datasets with different overall levels of image-text alignment. We now investigate more precisely how corpus alignment quality affects distillation through a controlled experiment. To isolate this effect, we construct controlled subsets of DataComp-\eliast{M}edium by varying the fraction $\rho$ of low-alignment image-text pairs while keeping the dataset size fixed (see \autoref{sec:appendix:mixture_ladder} for the construction). In \autoref{fig:aw_vs_alignment_quality}, we can see that, as the fraction of noisy captions increases, the absolute performance of both {\small CLIP-KD} and {\small CLIP-KD\,+\,\ours} decreases substantially. Nevertheless, using {\small\ours} consistently improves over {\small CLIP-KD} across the intermediate noise regimes, with gains of roughly $+2$ points, and up to $+2.6$ at $\rho=75\%$. The gain remains positive at $\rho=87.5\%$, but nearly vanishes when all captions are low-alignment ($+0.1$ at $\rho=100\%$). This suggests that alignment weighting is most beneficial when reliable and unreliable correspondences coexist, while its advantage naturally diminishes when little reliable correspondence supervision remains.

\paragraph{Sensitivity to the sharpness $\alpha$.}
\label{sec:exp:aw_sharpness}
We next examine the effect of the sharpness parameter $\alpha$, which controls the sharpness of the alignment weights. As shown in \autoref{fig:aw_sharpness}, performance of IN-1k ZS remains consistently above the unweighted {\small CLIP-KD} baseline over a broad range of values, reaching $51.4$ at $\alpha=2$ and $51.0$ with our default $\alpha=1$, compared with $48.3$ without {\small\ours}. Increasing $\alpha$ sharpens the weighting function, approaching a hard binary mask in which low-alignment pairs receive essentially no alignment-sensitive supervision, while their distillation losses remain active. Conversely, decreasing $\alpha$ makes the weights progressively more uniform, eventually approaching unit \eliast{weights ($w_i=1$)} and recovering the standard {\small CLIP-KD} objective. The broad plateau between these two extremes indicates that {\small\ours} does not rely on a narrowly tuned sharpness parameter~$\alpha$.

\begin{wraptable}{r}{0.53\linewidth}
    \centering
   \caption{\textbf{Training cost.} Computational overhead of {\small\ours} and batch-selection variants.}
    \vspace{-0.5em}
    \label{tab:training_cost}
    \setlength{\tabcolsep}{4pt}
    \resizebox{\linewidth}{!}{
    \begin{tabular}{lcccc}
        \toprule
        \textbf{Method} & TFLOPs & s/step & Rel.\ cost & Time (h) \\
        \midrule
        {\small CLIP-KD}
        & 1.16 & 1.56
        & 1.00$\times$ & 21.7 \\
        \quad + {\small\ours}
        & 1.16 & 1.57 &
        1.01$\times$ & 21.8 \\
        \quad + {\small I-ACID}
        & 1.16 & \textit{1.74} &
        \textit{1.12$\times$} & \textit{24.2} \\
        \quad + {\small H-ACID}
        & 1.36 & \textit{2.21}
        & \textit{1.42$\times$} & \textit{30.7} \\
        \quad + {\small H-ACID} + {\small\ours}
         & 1.36 & \textit{2.20}
         & \textit{1.41$\times$} & \textit{30.6} \\
        \bottomrule
    \end{tabular}
    }
    \vspace{-0.5em}
\end{wraptable}
\paragraph{Training cost.} As shown in \autoref{tab:training_cost}, {\small\ours} introduces virtually no computational overhead: adding {\small\ours} to {\small CLIP-KD} leaves the analytic FLOPs unchanged and increases the measured time per step by only $1\%$. \rebuttal{For {\small TIPSv2}, the additional forward pass of the teacher text encoder, otherwise unused during distillation, increases the time per step by $5.5\%$ on {\small CC12M} and $6.2\%$ on {\small DataComp-M}.} In contrast, {\small ACID} methods require caching teacher features for the full dataset and introduce additional cost during training. {\small I-ACID} loads teacher features for a super-batch $5\times$ larger than the training batch and performs adaptive sampling, resulting in approximately $1.12\times$ the {\small CLIP-KD} cost. {\small H-ACID} additionally performs a student forward pass over this super-batch, increasing the cost to approximately $1.42\times$. Adding {\small\ours} on top of {\small H-ACID} incurs no further overhead, confirming that {\small\ours} is essentially free once the teacher forward pass required for distillation is available.

\section{Conclusion}
\label{sec:conclusion}

In this paper, we revisit the common assumption that weakly aligned image-text pairs should be discarded when training vision-language models. While this is well motivated for contrastive pretraining, distillation introduces additional teacher supervision that can remain informative even when the observed image-text correspondence is unreliable. Based on this observation, we introduce alignment-aware distillation, which uses the teacher's image-text similarity to selectively modulate alignment-sensitive objectives while preserving teacher-derived supervision. Across different pretraining corpora and two complementary distillation protocols, CLIP-KD and TIPSv2, this simple strategy consistently improves student models while introducing \rebuttal{little to no} computational overhead. Our ablations further show that the benefit comes from distinguishing between supervision sources rather than globally reweighting or filtering samples. \rebuttal{Removing unusable pairs, such as corrupted images or captions that describe nothing, remains a useful curation step. Our results argue instead against dropping weakly aligned but usable pairs, which are better kept and reweighted.} More broadly, our results suggest that\rebuttal{, in knowledge distillation, the usefulness of a pair should not be judged from its alignment score alone: the same weakly aligned pair} can be unreliable for one objective yet informative for another.

\rebuttal{\textbf{Limitations and future work.} Our study leaves several questions open. Since {\small\ours} relies on the teacher's image-text scores, any bias or error of the teacher carries over to the weights. We did not study its effect on low-resource languages or non-Western image-text pairs, which deserves a dedicated study. Unlike filtering, {\small\ours} would still keep such pairs and their teacher supervision. Our experiments also cover students up to {\small ViT-B/16}, one teacher per distillation recipe, and corpora of up to a few hundred million pairs. Extending them to larger students and to pools of billions of pairs, such as {\small LAION-5B}~\citep{schuhmann2022laion} or the 12.8B-pair pool of {\small DataComp}~\citep{gadre2023datacomp}, is a natural next step.}

\section*{Ethics statement}
This work studies methods for improving vision\eliast{-}language model distillation and does not involve human subjects or the collection of new personal data. Our experiments use existing large-scale image\eliast{-}text datasets, which may inherit biases, inaccuracies, or other undesirable content from web data. Our method additionally relies on pretrained teacher models to estimate image\eliast{-}text alignment and may therefore inherit biases present in these models. These limitations should be considered when deploying models trained with the proposed approach. We follow the usage conditions of the datasets and pretrained models employed in our experiments.

\section*{Reproducibility statement}
We provide the full formulation of our alignment-aware distillation, including its online alignment scoring and calibration procedure, in the main paper. The experimental section specifies the datasets, teacher and student architectures, optimization settings, distillation objectives, and evaluation protocols used in our experiments. Additional implementation details, data-processing procedures, ablations, and complete per-dataset results are provided in the \eliast{Appendix}. We will open-source the training and evaluation code together with the pretrained student weights to facilitate reproduction and further study of our results.

\section*{AI use statement}
The authors use a generative AI assistant (Claude, Anthropic) to write and debug code, to give feedback on the experimental methodology, to help analyze results, and to draft and edit the text, the figure code, and the bibliography entries. The assistant is not used to generate data or to formulate mathematical claims. The synthetic captions of the recaptioning experiment (\autoref{tab:reacaption}) are produced by {\small Qwen3-VL-4B-Instruct} as part of the evaluated setting, not as an aid to writing or analysis. The authors have reviewed all AI-assisted work and take full responsibility for the content of this paper.

\ifreview \else
\section*{Acknowledgments}
This work was supported by the European Union's Horizon Europe research and innovation programme under grant agreement number 101214398 (ELLIOT).
This work was granted access to the HPC resources of IDRIS under the allocations A0201016980, A0201017542, A0211016979 and A0211018348 made by GENCI.
We acknowledge the EuroHPC Joint Undertaking for awarding the project EHPC-AIF-2026FL01-616 access to the EuroHPC supercomputer MareNostrum 5, hosted by BSC (Spain).
\fi

\bibliography{bib}
\bibliographystyle{iclr2027_conference}

\newpage
\appendix
\section{Appendix}
\label{sec:appendix}
This appendix provides implementation details and additional analyses. \autoref{sup:baselines} describes the baselines, \autoref{sup:eval_benchmarks} the evaluation benchmarks, and \autoref{sup:implemetation_details} the training hyperparameters of both distillation settings. \autoref{sec:appendix:score_distributions} compares the alignment-score distributions of {\small CC12M} and {\small DataComp-M}, \autoref{sec:appendix:online_scoring} measures the agreement between online and offline teacher scores, and \autoref{sec:appendix:mixture_ladder} explains how the controlled alignment-quality subsets of {\small DataComp-M} are built. \autoref{sec:appendix:fine_grained} reports the per-dataset fine-grained zero-shot results, \autoref{sec:appendix:clip_fd} applies {\small\ours} to a simpler {\small CLIP+FD} objective and varies the {\small FD} weight, and \autoref{sec:appendix:laion} scales the full recipe to {\small LAION}. \rebuttal{\autoref{sec:appendix:seeds} measures the variation across random seeds and evaluates other student backbones, \autoref{sec:appendix:variants} compares {\small\ours} with two variants of its weighting, and \autoref{sec:appendix:low_score} examines, with a human study, what a low teacher score flags in each corpus.}
\vspace{4em}
\startcontents[appendix]
\printcontents[appendix]{l}{2}{\setcounter{tocdepth}{2}}

\newpage
\subsection{Baselines}
\label{sup:baselines}

\paragraph{CLIP-KD.}
CLIP-KD~\eliast{\citep{DBLP:conf/cvpr/YangAHBYYDX24}} distills a CLIP teacher into a smaller student
through a combination of objectives. We use the standard CLIP contrastive loss
together with interactive contrastive learning (ICL), contrastive relational
distillation (CRD) and cosine feature distillation (FD), with the weights given
in~\autoref{tab:hyperparams}. We note that, for FD, we did not use the MSE distance because its range depends on the teacher embedding dimension, which make the loss weight ($\lambda_{\mathrm{FD}}=2000$) provided in~\citet{DBLP:conf/cvpr/YangAHBYYDX24} not transferable across teachers with different embedding dimensions (see \autoref{sec:appendix:clip_fd} for more details). CLIP-KD trains on uniformly sampled
batches, and serves as our primary baseline.

\paragraph{Active data curation (I-ACID and H-ACID).}
ACID~\citep{DBLP:conf/cvpr/UdandaraoPNEATX25} treats distillation as an online batch-selection problem: rather than changing the objective, a large frozen teacher model guides which examples are presented to the student. At each training step, a super-batch $\mathcal S$ of candidate image--text pairs is sampled uniformly, from which a training batch $\mathcal B\subset\mathcal S$ is selected. For filtering ratio $f\in[0,1)$, its size is $|\mathcal B|=(1-f)|\mathcal S|$.

Because the contrastive loss depends on the other examples in the batch, ACID constructs $\mathcal B$ iteratively. Let $\mathcal B_r$ denote the subset selected after iteration $r$, and $\mathcal L(\mathcal C;\theta)$ the image--text contrastive loss evaluated on a batch $\mathcal C$ using the model with weights $\theta$. Each remaining candidate $x_i\in\mathcal S\setminus\mathcal B_r$ is scored by evaluating the temporary batch $\mathcal B_r\cup\{x_i\}$. In our experiments, we use the softmax contrastive loss to match the CLIP-like PE-Core teacher. Since this loss is zero for a singleton batch, the initial subset is sampled uniformly. Subsequent iterations score candidates conditionally on the already selected subset, thereby accounting for their contrastive interactions with $\mathcal B_r$.

I-ACID uses the frozen teacher model $\theta_{\mathrm T}$ and assigns
\begin{equation}
s^{\mathrm{I\text{-}ACID}}_i
=
-\mathcal L(\mathcal B_r\cup\{x_i\};\theta_{\mathrm T}),
\end{equation}
thereby favoring candidates that yield a low contrastive loss under the teacher. H-ACID instead uses the \emph{learnability} score
\begin{equation}
s^{\mathrm{H\text{-}ACID}}_i
=
\mathcal L(\mathcal B_r\cup\{x_i\};\theta_{\mathrm S})
-
\mathcal L(\mathcal B_r\cup\{x_i\};\theta_{\mathrm T}),
\end{equation}
where $\theta_{\mathrm S}$ denotes the current student weights. It
favors candidates
well modeled by the teacher but remain difficult for the student. The resulting scores define the conditional sampling distribution
\begin{equation}
p(x_i\mid\mathcal B_r)
\propto
\exp(s_i),
\end{equation}
used to extend $\mathcal B_r$ until the target training-batch size is reached.

In our experiments, we apply I-ACID and H-ACID selection on top of the full CLIP-KD objective, so that the comparison isolates the effect of data selection. We otherwise use the hyperparameters proposed in the original paper.

\paragraph{Hard filtering.}
As a static, offline alternative, we compute the teacher's image-text cosine
similarity for every training pair once before training and discard the
tertile with the lowest scores. The student is then trained on the remaining
pairs with the standard CLIP-KD objective for the same number of steps. Unlike
ACID, this removes data permanently and does not adapt to the student during
training.

\subsection{Details on \eliast{e}valuation \eliast{b}enchmarks}
\label{sup:eval_benchmarks}

On ImageNet-1k~\citep{imagenet}, we evaluate zero-shot classification,
linear probing, and weighted $k$-NN on frozen representations. To assess
robustness under distribution shift, we report zero-shot accuracy on
ImageNet-V2~\citep{recht2019imagenet}, ImageNet-R~\citep{hendrycks2021many},
and ImageNet-Sketch~\citep{wang2019learning}. We evaluate image-to-text and
text-to-image retrieval on COCO~\citep{lin2014microsoft} and
Flickr30k~\citep{young2014image} using the standard Karpathy test splits
(5k and 1k images, respectively), reporting Recall@1. Finally, we measure
zero-shot transfer on nine fine-grained classification datasets: Caltech101~\citep{caltech},
OxfordPets~\citep{oxfordpets}, StanfordCars~\citep{stanfordcars}, Flowers102~\citep{flowers102}, Food101~\citep{food101}, FGVC-Aircraft~\citep{aircraft},
SUN397~\citep{sun397}, DTD~\citep{dtd}, and UCF101~\citep{ucf101}. For these, we follow the
train/validation/test \eliast{splits} proposed by~\eliast{\citet{zhou2022learning}}, which are standard
for evaluating vision-language models, and report top-1 accuracy on the test
split.

\subsection{Training details}
\label{sup:implemetation_details}

We summarize all the training hyperparameters of \ours in~\autoref{tab:hyperparams}. We provide details for both of our distillation settings.

\begin{table*}[h]
\centering
\caption{Training hyperparameters for both distillation settings.}
\label{tab:hyperparams}
\resizebox{0.95\linewidth}{!}{
\begin{tabular}{lcc}
\toprule
\textbf{Hyperparameter} & \textbf{CLIP-KD} & \textbf{TIPSv2} \\
\midrule
\multicolumn{3}{l}{\textit{Model}} \\[1pt]
Teacher (frozen)            & PE-Core-G14-448 & TIPSv2-g/14 \\
Student image encoder       & ViT-B/16 & ViT-B/14 \\
Student text encoder        & 12 layers, width 512, 8 heads & 12 layers, width 512, 8 heads \\
Text context length         & 77 & 77 \\
Tokenizer                   & CLIP BPE & CLIP BPE \\
Embedding dimension         & 512 & 512 \\
Student initialization      & from scratch & from scratch \\
Drop path rate              & 0 & 0 \\
\midrule
\multicolumn{3}{l}{\textit{Objectives}} \\[1pt]
Losses                      & CLIP, ICL, CRD, FD & CLIP, DINO, iBOT \\
Loss weights                & $\lambda_{\text{FD}}{=}8$, $\lambda_{\text{ICL}}{=}\lambda_{\text{CRD}}{=}1$ & $\lambda_{\text{CLIP}}{=}\lambda_{\text{DINO}}{=}1$, $\lambda_{\text{iBOT}}{=}2$ \\
Initial CLIP temperature    & 0.07 & 0.07 \\
Initial ICL temperature     & 0.07 & -- \\
Learned temperatures        & CLIP, ICL & CLIP \\
Maximum logit scale         & 100 & 100 \\
CRD student temperature     & shared with CLIP & -- \\
CRD teacher temperature     & teacher's own (frozen) & -- \\
CRD negatives               & in-batch & -- \\
\midrule
\multicolumn{3}{l}{\textit{Self-supervised heads (TIPSv2)}} \\[1pt]
Number of global crops      & -- & 1 \\
Number of local crops       & -- & 6 \\
Global crop size            & -- & 224 \\
Local crop size             & -- & 98 \\
iBOT mask ratio (iBOT++)    & -- & 0 \\
Number of prototypes (DINO / iBOT) & -- & 32{,}768 \\
Head hidden dimension       & -- & 2048 \\
Head bottleneck dimension   & -- & 256 \\
Student temperature         & -- & 0.1 \\
DINO teacher temperature    & -- & 0.07 \\
iBOT teacher temperature, start & -- & 0.04 \\
iBOT teacher temperature, end   & -- & 0.07 \\
iBOT teacher temperature warmup steps & -- & 10k \\
\midrule
\multicolumn{3}{l}{\textit{Optimization}} \\[1pt]
Optimizer                   & AdamW & AdamW \\
$\beta_1, \beta_2$          & 0.9, 0.98 & 0.9, 0.98 \\
$\epsilon$                  & $10^{-6}$ & $10^{-6}$ \\
Peak learning rate          & $5 \times 10^{-4}$ & $5 \times 10^{-4}$ \\
Weight decay                & 0.2 & 0.2 \\
No weight decay on          & biases, norms, temperatures, tokens & biases, norms, temperatures, tokens \\
Gradient clipping           & none & none \\
LR schedule                 & warmup-stable-drop & warmup-stable-drop \\
Warmup (fraction of steps)  & 5\% & 5\% \\
Linear drop (fraction of steps) & last 15\% & last 15\% \\
Final learning rate         & $5 \times 10^{-5}$ & $5 \times 10^{-5}$ \\
Global batch size           & 16{,}384 & 16{,}384 \\
Training steps (main)       & 50k & 50k \\
Training steps (ablations)  & 20k & 20k \\
Precision                   & bf16 mixed & bf16 mixed \\
Local batch size            & 256 & 256 \\
Hardware                    & $64\times$ H100 & $64\times$ H100 \\
\midrule
\multicolumn{3}{l}{\emph{Soft-gate weighting}} \\[1pt]
sharpness $\alpha$                    & 1 & 1 \\
EMA momentum $\beta$        & 0.99 & 0.99 \\
\bottomrule
\end{tabular}
}
\end{table*}

\newpage
\subsection{Alignment-score distributions of the training corpora}
\label{sec:appendix:score_distributions}

\begin{figure}[htb]
    \centering
    \includegraphics[width=0.85\linewidth]{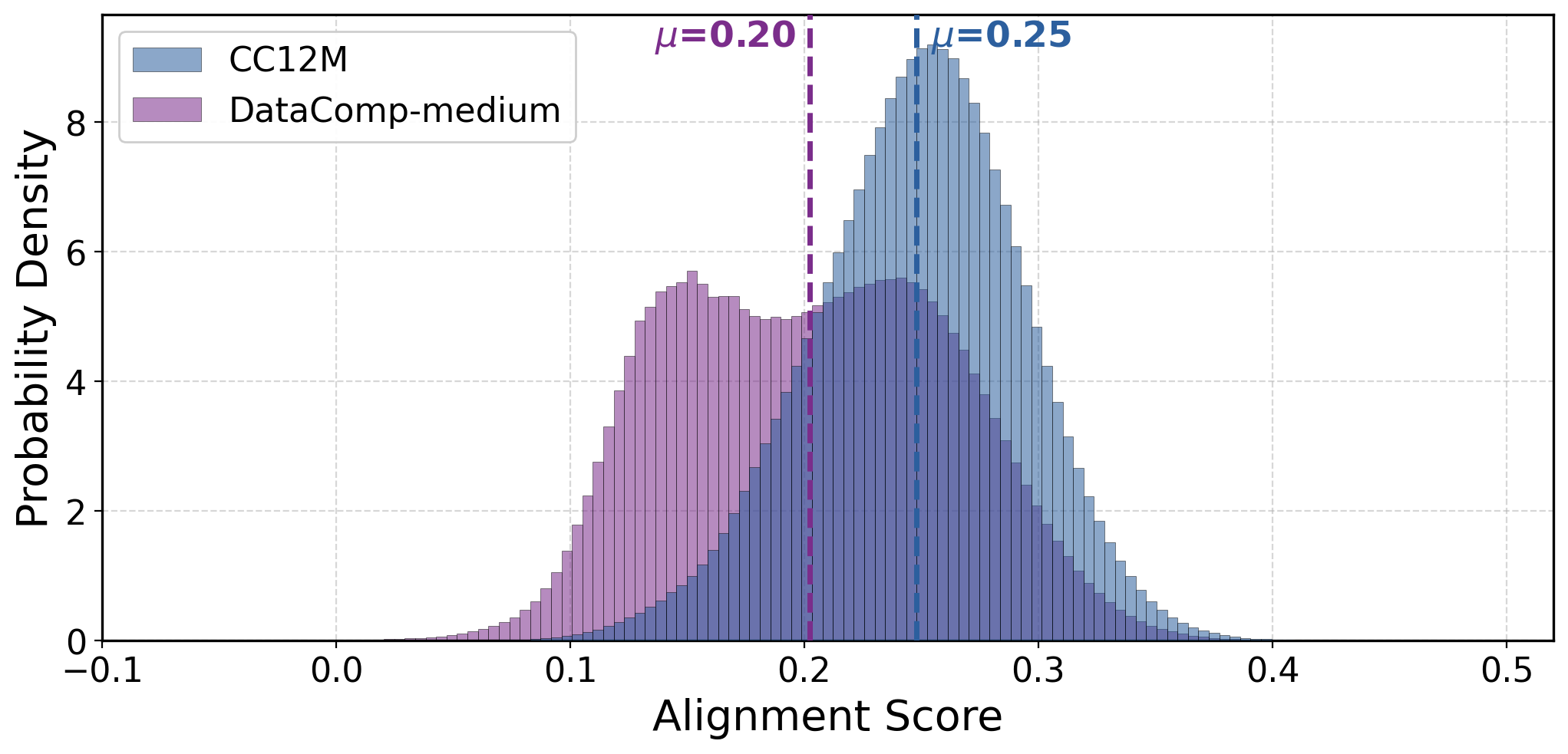}
    \caption{\textbf{Alignment-score distributions of the two training corpora.} Density
    histogram of the teacher image-text alignment score, i.e., the cosine similarity between the
    PE-Core-G14 image and text embeddings, over the $9$M pairs of CC12M (blue) and over a random
    $9$M subset of DataComp-\eliast{M}edium (purple). The dashed lines mark the mean of each corpus.}
    \label{fig:alignment_distribution_corpora}
\end{figure}

The weighting function of \autoref{sec:alignment_weighting} carries no corpus-specific constant: its center and scale are estimated online from the teacher scores of the current batch. \autoref{fig:alignment_distribution_corpora} shows why this is needed. The two corpora used in the experiments do not share the same score distribution. CC12M is unimodal and centered at $0.25$, with a short left tail. DataComp-\eliast{M}edium is bimodal and centered at $0.20$: besides a mode that overlaps the CC12M one, it carries a second mode near $0.15$, made of pairs whose caption badly describes the image. A center and a scale fixed once for CC12M would therefore downweight a large part of DataComp-\eliast{M}edium, and conversely, whereas the running median and quartile deviation track each corpus and keep the weights centered on $1$ in both cases.

\subsection{Online vs.\ offline alignment scores}
\label{sec:appendix:online_scoring}

By default, {\small\ours} reads the alignment score off the teacher forward pass that distillation already requires (\autoref{sec:alignment_weighting}). This online score departs from an offline reference in two ways: the teacher sees the $224\times224$ training view instead of the image at its native $448$ resolution, and this view is a random crop (scale $[0.9, 1]$) instead of the full image. To separate the two factors, $200$k {\small CC12M} pairs are scored three times by the PE-Core-G14 teacher: offline at $448$ (the reference), offline on the full image resized to $224$ (A), and online on the $224$ training view (B).

\begin{figure}[hb]
    \centering
    \includegraphics[width=\linewidth]{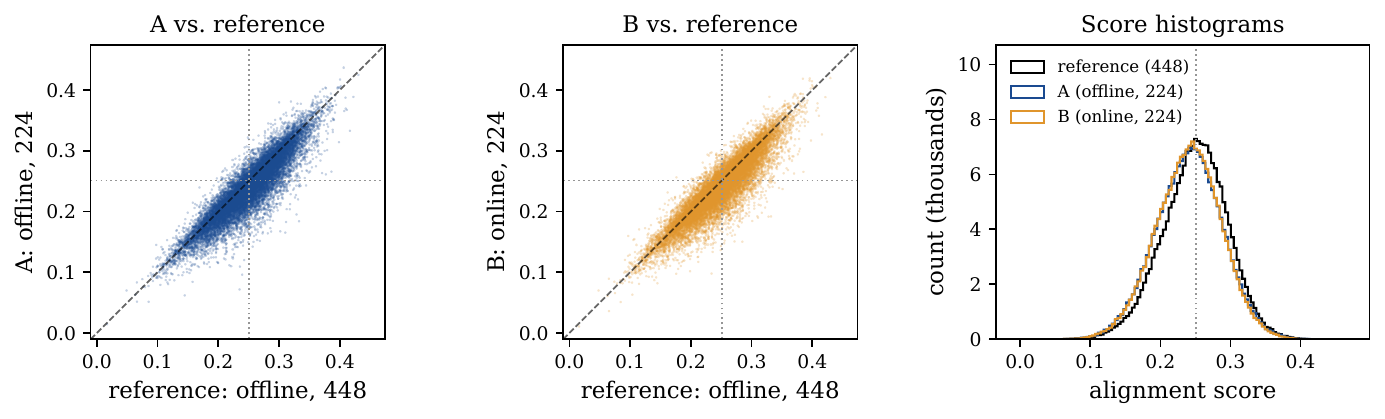}
    \caption{\textbf{Online and offline teacher alignment scores.} PE-Core-G14 alignment score of
    $200$k {\small CC12M} pairs. Left: offline score of the full image resized to $224$ (A) against
    the offline reference at the teacher's native $448$ resolution. Middle: online score of the
    $224$ training view (B) against the same reference. The dashed line is the identity. Right:
    histograms of the three scores. The dotted lines mark $0.25$, the median of the reference
    scores.}
    \label{fig:teacher_score_online_offline}
\end{figure}

\autoref{tab:teacher_score_online_offline} shows that both $224$ scores correlate with the reference at a Spearman $\rho$ of $0.90$, while A and B agree with each other at $\rho=0.96$. The disagreement with the reference therefore comes from the lower input resolution, and computing the score on the training crop inside the forward pass adds little to it. \autoref{fig:teacher_score_online_offline} shows the second effect of resolution: the whole distribution shifts down by about $0.01$ (median $0.251$ at $448$, $0.242$ at $224$) with an unchanged spread (quartile deviation $0.031$ vs.\ $0.031$--$0.032$). Measured against the fixed reference median $0.25$, this offset alone moves the share of pairs below the center from $49\%$ to $57\%$, and caps the same-side agreement with the reference at $86\%$. The online calibration of \autoref{eq:emadistrib} does not use a fixed center: it tracks the median and quartile deviation of the scores that actually enter the weights, so the offset is absorbed and only the rank disagreement measured by $\rho$ remains. This is consistent with the ablation of \autoref{sec:4_ablations}, where online and offline scoring reach the same IN-1k zero-shot accuracy ($51.0$).

\begin{table}[ht]
    \centering
    \caption{\textbf{Agreement between online and offline teacher alignment scores.} $200$k
    {\small CC12M} pairs scored by PE-Core-G14. Reference: offline score at $448$. A: offline score
    at $224$. B: online score of the $224$ training view. Pearson and Spearman correlations,
    same-side agreement (fraction of pairs that fall on the same side of the reference median
    $0.25$ under both scores), and mean score shift.}
    \label{tab:teacher_score_online_offline}
    \setlength{\tabcolsep}{5pt}
    \begin{tabular}{lcccc}
        \toprule
        Comparison & Pearson $r$ & Spearman $\rho$ & Same side (\%) & Mean shift \\
        \midrule
        A (offline $224$) vs.\ reference ($448$) & 0.909 & 0.902 & 86.3 & $-0.009$ \\
        B (online $224$) vs.\ reference ($448$)  & 0.908 & 0.900 & 86.2 & $-0.009$ \\
        B (online $224$) vs.\ A (offline $224$)  & 0.962 & 0.959 & 92.3 & $-0.001$ \\
        \bottomrule
    \end{tabular}
\end{table}

\subsection{Controlled alignment-quality subsets of {\small DataComp-M}}
\label{sec:appendix:mixture_ladder}

The experiment in \autoref{fig:aw_vs_alignment_quality} isolates the effect of pretraining alignment quality while keeping the training setting otherwise unchanged. Alternative constructions make this difficult to achieve. For example, partitioning the data into disjoint score ranges, such as low-, medium-, and high-alignment terciles, also changes the underlying image distribution and potentially the difficulty of downstream transfer. Similarly, progressively filtering to the top-$p\%$ of pairs changes the dataset size and, under a fixed step budget, the number of epochs seen during training. Since repeated exposure to the retained pairs is itself one of the effects induced by filtering, this would confound alignment quality with data reuse. We instead construct subsets of identical size from a common pool and vary only the proportion $\rho$ of low-alignment pairs.

\begin{wraptable}{r}{0.5\linewidth}
    \centering
    \caption{\textbf{Composition of the {\small DataComp-M} alignment-quality analysis.} Each subset holds
    $10$M pairs. $C_i$ and $N_i$ are disjoint $2.5$M chunks sampled from the clean (above-median) and
    noisy (below-median) half of the pool, and $\rho$ is the fraction of pairs taken from the noisy half.}
    \label{tab:appendix_mixture_ladder}
    \begin{tabular}{cl}
        \toprule
        $\rho$ & Chunks \\
        \midrule
        $0\%$    & $C_1$, $C_2$, $C_3$, $C_4$ \\
        $25\%$   & $C_1$, $C_2$, $C_3$, $N_1$ \\
        $50\%$   & $C_1$, $C_2$, $N_1$, $N_2$ \\
        $75\%$   & $C_1$, $N_1$, $N_2$, $N_3$ \\
        $87.5\%$ & $N_1$, $N_2$, $N_3$, half $N_4$, half $C_1$ \\
        $100\%$  & $N_1$, $N_2$, $N_3$, $N_4$ \\
        \bottomrule
    \end{tabular}
\end{wraptable}

We begin from the $80$M-pair {\small DataComp-M} pool and score all pairs with the PE-Core-G14 teacher using the $224\times224$ view employed by the weighting mechanism during training (\autoref{sec:appendix:online_scoring}). The pool is divided at the median teacher score into higher- and lower-alignment halves. From each half, we sample four disjoint chunks of $2.5$M pairs, denoted $C_1,\ldots,C_4$ (clean) and $N_1,\ldots,N_4$ (not clean), respectively. Each experimental subset contains four chunks, for a total of $10$M pairs, with the clean-to-noisy composition varied to produce the six mixtures reported in \autoref{tab:appendix_mixture_ladder}. Consecutive mixtures retain three of the same four chunks, reducing variation due to resampling between neighbouring points. As $\rho$ increases, the mean teacher score decreases monotonically, from $0.239$ at $\rho=0$ to $0.190$ at $\rho=50\%$ and $0.142$ at $\rho=100\%$. The $\rho=50\%$ mixture contains equal proportions from the two halves and therefore preserves the overall score distribution of the original pool, and we mark this point accordingly in \autoref{fig:aw_vs_alignment_quality}.

For each mixture, we train a {\small CLIP-KD} student and its {\small\ours} counterpart from scratch using the same ablation setting as in \autoref{tab:hyperparams}. The comparison keeps both the optimization budget and the degree of sample reuse fixed across the alignment ladder. \autoref{fig:aw_vs_alignment_quality} reports ImageNet-1k zero-shot top-1 accuracy at the final checkpoint.

\rebuttal{\paragraph{Sample reuse and the gain on DataComp-M.} This setting also helps explain why the gain of {\small\ours} is smaller on {\small DataComp-M} than on {\small CC12M} (\autoref{tab:cc12m_alignment_aware_imagenet}). The $\rho=50\%$ mixture has the same score distribution as the full pool but is eight times smaller ($10$M against $80$M pairs), so that with the same $20$k-step budget, each of its pairs is seen eight times more often. {\small\ours} improves ImageNet-1k zero-shot accuracy by $+2.1$ points on the mixture, against $+1.1$ on the full pool. In addition to the level of noise, the number of times each pair is revisited thus appears to matter: at the full recipe, the pairs of {\small DataComp-M} are seen about nine times less often than those of {\small CC12M}.}

\subsection{Detailed \eliast{f}ine-grained zero-shot classification results}
\label{sec:appendix:fine_grained}

The detailed results in \autoref{tab:coop10} show that the gains from {\small\ours} are broadly distributed across the fine-grained evaluation datasets. On {\small CC12M}, {\small CLIP-KD\,+\,\ours} improves all nine benchmarks, raising the average from $51.6$ to $55.3$ ($+3.7$). {\small\ours} also remains complementary to adaptive selection, bringing {\small I-ACID} from $+0.7$ to $+3.6$ over {\small CLIP-KD}, and {\small H-ACID} from $-0.4$ to $+1.9$.

The same trend holds on {\small DataComp-M}, where {\small\ours} improves {\small CLIP-KD} from $56.0$ to $57.2$ and further strengthens {\small I-ACID}, reaching $60.1$ average accuracy ($+4.1$ over {\small CLIP-KD}). By contrast, the effect of explicit data cleaning is more corpus-dependent: filtering helps on {\small DataComp-M} but hurts on {\small CC12M}, while recaptioning strongly benefits {\small CC12M} but slightly degrades {\small DataComp-M}. In these settings, {\small\ours} generally preserves or improves performance, suggesting that alignment weighting is most consistently useful as a complement to distillation and adaptive sample selection, whereas its benefit after explicit data cleaning depends on the remaining alignment variability.

\begin{table}[h]
    \centering
    \caption{\textbf{Fine-grained zero-shot classification results.}
     Avg.\ $\Delta$ denotes the average performance difference with respect to CLIP-KD across all reported datasets.}
    \vspace{-0.5em}
    \label{tab:coop10}
    \setlength{\tabcolsep}{4pt}
    \resizebox{0.99\linewidth}{!}{
    \begin{NiceTabular}{@{\hspace{5pt}}c@{\hspace{6pt}}lccccccccccc}

        \toprule
        &
        \multirow{-2}{*}{\textbf{Method}}
        & \rotatebox{80}{ Caltech}
        & \rotatebox{80}{ Pets}
        & \rotatebox{80}{ Cars}
        & \rotatebox{80}{ Flowers}
        & \rotatebox{80}{ Food}
        & \rotatebox{80}{ Aircraft}
        & \rotatebox{80}{ SUN}
        & \rotatebox{80}{ DTD}
        & \rotatebox{80}{ UCF}
        & \rotatebox{80}{ Average}
        &
        \multirow{-2.4}{*}{ \textbf{Avg.} $\Delta$}
        \rule{0pt}{2.6em} \\
        \midrule

        & Teacher: PE-Core-G14
        & 97.2 & 96.0 & 94.4 & 89.2 & 93.0 & 70.1 & 77.0 & 63.7 & 85.2
        & 85.1 & -- \\

        \midrule

        \Block[fill=dataset_gray]{10-1}
        {\rotatebox[origin=c]{90}{\emph{CC12M (9M)}}}

        & CLIP-KD
        & 86.7 & 84.1 & 38.6 & 46.9 & 60.1 & 5.8 & 59.3 & 34.7 & 48.2
        & 51.6 & -- \\

        \oursrow
        & \quad +  {\small \ours}
        & \textbf{89.3} & \textbf{84.6} & \textbf{41.9}
        & \textbf{50.5} & \textbf{64.4} & \textbf{8.3}
        & \textbf{64.0} & \textbf{39.5} & \textbf{55.0}
        & \textbf{55.3} & \textbf{+3.7} \\

        \cmidrule(lr){2-13}

        & \quad +  I-ACID
        & 88.6 & 81.3 & 40.3 & 44.2 & 61.6 & 7.3 & 60.9 & 34.9 & 51.6
        & 52.3 & +0.7 \\

        \oursrow
        & \quad +  I-ACID + {\small \ours}
        & \textbf{88.9} & \textbf{83.9} & \textbf{43.6} & \textbf{48.8} & \textbf{64.8} & \textbf{9.0} & \textbf{63.9} & \textbf{41.0} & \textbf{53.1} & \textbf{55.2} & \textbf{+3.6}\\

        \cmidrule(lr){2-13}

        & \quad +  H-ACID
        & 85.8 & 80.9 & 38.9 & 44.4 & 60.0 & 6.9 & 59.9 & 33.3 & 50.6
        & 51.2 & \eliast{$-$}0.4 \\

        \oursrow
        & \quad +  H-ACID + {\small \ours}
        & \textbf{88.8} & \textbf{83.2} & \textbf{40.6} & \textbf{47.0} & \textbf{62.2} & \textbf{7.4} & \textbf{62.3} & \textbf{36.9} & \textbf{53.1}
        & \textbf{53.5} & \textbf{+1.9} \\

        \cmidrule(lr){2-13}

        & \quad +  Filtering
        & 84.8 & \textbf{80.4} & \textbf{36.5} & \textbf{44.6} & \textbf{56.8} & \textbf{7.4} & \textbf{58.6} & 36.5 & \textbf{49.1}
        & \textbf{50.5} & \eliast{$-$}1.1 \\

        \oursrow & \quad +  Filtering + {\small \ours}
        & \textbf{85.7} & 80.3 & \textbf{36.5} & 42.5 & 56.5 & 7.0 & 58.5 & \textbf{39.1} & 47.1
        & 50.4 & \eliast{$-$}1.2 \\

        \cmidrule(lr){2-13}

        & \quad +  Recaption
        & \textbf{91.9} & 82.0 & 45.9 & 49.5 & 69.4 & \textbf{10.5} & 63.7 & \textbf{48.9} & 59.7
        & 57.9 & +6.3 \\

        \oursrow & \quad +  Recaption + {\small \ours}
        & 91.3 & \textbf{82.4} & \textbf{46.8} & \textbf{50.9} & \textbf{70.7} & 9.2 & \textbf{65.2} & 47.1 & \textbf{60.6}
        & \textbf{58.2} & \textbf{+6.6} \\

        \midrule

        \Block[fill=dataset_gray]{10-1}
        {\rotatebox[origin=c]{90}{\emph{DataComp-M (80M)}}}

        & CLIP-KD
        & 90.5 & 70.0 & 65.4 & \textbf{46.2} & 70.4 & 5.5
        & 60.3 & \textbf{44.0} & 51.6
        & 56.0 & -- \\

        \oursrow
        & \quad +  {\small \ours}
        & \textbf{91.4} & \textbf{74.9} & \textbf{67.3}
        & 44.4 & \textbf{72.0} & \textbf{7.0}
        & \textbf{61.5} & 43.1 & \textbf{52.9}
        & \textbf{57.2} & +1.2 \\

        \cmidrule(lr){2-13}

        & \quad +  I-ACID
        & 91.9 & 76.4 & 70.6
        & 49.5 & 72.2 & \textbf{8.3}
        & 61.7 & 45.7 & 51.6
        & 58.7 & +2.7 \\

        \oursrow
        & \quad +  I-ACID + {\small \ours}
        & \textbf{92.1} & \textbf{76.5} & \textbf{72.7}
        & \textbf{52.0} & \textbf{74.3} & 8.0
        & \textbf{62.9} & \textbf{47.9} & \textbf{54.8}
        & \textbf{60.1} & \textbf{+4.1} \\

        \cmidrule(lr){2-13}

        & \quad +  H-ACID
        & 91.4 & 73.0 & 67.2
        & 49.5 & \textbf{73.6} & \textbf{7.6}
        & 60.5 & \textbf{46.9} & \textbf{54.2}
        & 58.2 & +2.2 \\

        \oursrow
        & \quad +  H-ACID + {\small \ours}
        & \textbf{91.8} & \textbf{76.5} & \textbf{67.8}
        & \textbf{50.8} & 72.9 & 7.4
        & \textbf{61.7} & 45.6 & 53.8
        & \textbf{58.7} & \textbf{+2.7} \\

        \cmidrule(lr){2-13}
        & \quad +  Filtering
        & \textbf{92.1} & 72.2 & 70.8 & \textbf{51.4} & 72.1 & 6.0 & \textbf{61.6} & 46.3 & \textbf{51.8}
        & 58.3 & +2.3 \\

        \oursrow & \quad +  Filtering + {\small \ours}
        & \textbf{92.1} & \textbf{75.3} & \textbf{71.8} & 51.1 & \textbf{73.4} & \textbf{7.7} & 61.5 & \textbf{46.9} & \textbf{51.8}
        & \textbf{59.1} & \textbf{+3.1} \\
         \cmidrule(lr){2-13}

        & \quad +  Recaption
        & 91.0 & 67.5 & 53.3 & 43.4 & 67.9 & \textbf{5.0} & 59.9 & 50.7 & 58.0
        & 55.2 & \eliast{$-$}0.8 \\

        \oursrow & \quad +  Recaption + {\small \ours}
        & \textbf{91.3} & \textbf{69.0} & \textbf{56.9} & \textbf{46.5} & \textbf{69.0} & 4.5 & \textbf{62.6} & \textbf{51.2} & \textbf{58.2}
        & \textbf{56.6} & \textbf{+0.6} \\

        \bottomrule
    \end{NiceTabular}
    }
\end{table}

\newpage
\subsection{{\small\ours} under a feature-distillation-only objective}
\label{sec:appendix:clip_fd}
\label{sec:appendix:lambda_fd}

To verify that the benefits of {\small\ours} are not specific to the full {\small CLIP-KD} recipe, we consider a simpler distillation setting using only the {\small CLIP} contrastive loss and feature distillation ({\small FD}), without {\small ICL} and {\small CRD}.

Both this baseline and the full recipe need a weight for the {\small FD} term. {\small CLIP-KD}~\citep{DBLP:conf/cvpr/YangAHBYYDX24} implements {\small FD} as a mean squared error (MSE) between the $\ell_2$-normalized projected student embedding $\hat{\mathbf s}$ and the normalized teacher embedding $\hat{\mathbf t}$, averaged over the $D_{\mathrm T}$ teacher dimensions, with weight $\lambda_{\mathrm{MSE}}=2000$. Our {\small FD} uses instead the cosine distance between the embeddings ${\mathbf s}$ and ${\mathbf t}$. On unit vectors these two losses are proportional, $\|\hat{\mathbf s}-\hat{\mathbf t}\|^2/D_{\mathrm T} = 2\,(1-\cos(\mathbf s,\mathbf t))/D_{\mathrm T}$, so they have the same value and gradient when $\lambda_{\mathrm{cos}} = 2\,\lambda_{\mathrm{MSE}}/D_{\mathrm T}$. The MSE weight therefore depends on the teacher embedding dimension, while the cosine weight does not. In the {\small CLIP-KD} ablation setting (ViT-B/16 teacher, $D_{\mathrm T}=512$), $\lambda_{\mathrm{MSE}}=2000$ corresponds to $\lambda_{\mathrm{cos}}\approx 7.8$, which motivates setting $\lambda_{\mathrm{FD}}=8$. Keeping $\lambda_{\mathrm{MSE}}=2000$ with the {\small PE-Core-G14} teacher ($D_{\mathrm T}=1280$) would instead give $\lambda_{\mathrm{cos}}\approx 3.1$.

As shown in \autoref{tab:appendix_clip_fd}, {\small\ours} consistently improves this {\small CLIP+FD} baseline across both corpora and every evaluation family, yielding average gains of $+4.7$ points on {\small CC12M} and $+1.7$ on {\small DataComp-M}. On {\small CC12M}, ImageNet-1k zero-shot accuracy increases from $49.7$ to $54.9$, while the gains also extend to all three distribution shifts and all four retrieval metrics. For instance, ImageNet-R improves from $63.1$ to $68.4$ and Flickr30k image-to-text retrieval from $77.9$ to $85.3$. The same consistency holds on {\small DataComp-M}, where {\small\ours} improves every reported shift and retrieval metric. Interestingly, {\small CLIP+FD} is not uniformly weaker than the full {\small CLIP-KD} recipe: on {\small CC12M}, it achieves higher linear-probe and $k$-NN accuracy ($73.0/67.8$ vs.\ $70.9/66.3$), and this advantage is preserved with {\small\ours} ($75.3/70.2$ vs.\ $73.1/68.5$). This indicates that the additional {\small CLIP-KD} objectives change the balance between downstream properties rather than uniformly improve every evaluation criterion.

The fine-grained results in \autoref{tab:appendix_clip_fd_coop10} provide the same picture. With {\small CLIP+FD}, {\small\ours} improves the average by $+4.3$ points on {\small CC12M} and $+1.9$ on {\small DataComp-M}, with gains on seven of nine and eight of nine evaluation datasets, respectively. Moreover, the overall gains from {\small\ours} under {\small CLIP+FD} are larger than those obtained with the full {\small CLIP-KD} objective on both corpora ($+4.7$ vs.\ $+3.5$ on {\small CC12M} and $+1.7$ vs.\ $+1.1$ on {\small DataComp-M}). These results show that the effectiveness of alignment weighting does not depend on {\small ICL} or {\small CRD} and extends to a simpler contrastive-plus-feature-distillation objective.

\autoref{tab:lambda_fd_sweep} varies $\lambda_{\mathrm{FD}}$ over $\{1, 3, 8\}$ for {\small CLIP+FD} and {\small CLIP-KD}. Both baselines improve as the weight increases, and $\lambda_{\mathrm{FD}}=8$ gives the best zero-shot and linear-probing accuracy in both cases. {\small\ours} improves its baseline at every weight, by $+2.1$ to $+4.8$ points in zero-shot and $+1.3$ to $+2.3$ in linear probing. The gains reported in the main paper thus do not depend on the choice of $\lambda_{\mathrm{FD}}$.

\begin{table}[t]
    \centering
    \caption{\textbf{{\small\ours} under a feature-distillation-only objective.}
    All students use the same ViT-B/16 architecture and are trained for 50k steps.
    CLIP+FD denotes the student trained with the contrastive and feature-distillation terms only, and CLIP-KD adds the ICL and CRD terms.
    We report ImageNet-1k zero-shot, linear probing, weighted $k$-NN, distribution-shift classification, image-text retrieval, and average fine-grained classification performance.
    Avg.\ $\Delta$ denotes the average performance difference with respect to the corresponding unweighted baseline across all reported metrics.}
    \vspace{-0.5em}
    \label{tab:appendix_clip_fd}
    \setlength{\tabcolsep}{4pt}
    \resizebox{0.99\linewidth}{!}{
    \begin{NiceTabular}{@{\hspace{4pt}}c@{\hspace{5pt}} lcccccccccccc}

        \toprule
        &
        \multirow{3.2}{*}{\quad \textbf{Method}}
        & \multicolumn{3}{c}{ImageNet-1k}
        & \multicolumn{3}{c}{Distrib. Shift}
        & \multicolumn{2}{c}{I2T retrieval}
        & \multicolumn{2}{c}{T2I retrieval}
        & \multirow{2}{*}{\shortstack{Fine-\\grained}}
        & \multirow{2}{*}{\textbf{Avg.\ $\Delta$}}\\

        \cmidrule(lr){3-5}
        \cmidrule(lr){6-8}
        \cmidrule(lr){9-10}
        \cmidrule(lr){11-12}

        &
        & {\small ZS} & {\small LP} & {\small \eliast{$k$-}NN}
        & {\small IN-V2} & {\small IN-R} & {\small IN-S}
        & {\small COCO} & {\small Flickr}
        & {\small COCO} & {\small Flickr}
        &
        & \\
        \midrule

        \Block[fill=dataset_gray]{4-1}
        {\rotatebox[origin=c]{90}{\emph{CC12M}}}

        & CLIP+FD
        & 49.7 & 73.0 & 67.8
        & 42.8 & 63.1 & 37.5
        & 48.0 & 77.9 & 33.6 & 63.0
        & 44.4 & -- \\

        \oursrow
        & \quad + {\small \ours}
        & \textbf{54.9} & \textbf{75.3} & \textbf{70.2}
        & \textbf{47.7} & \textbf{68.4} & \textbf{42.5}
        & \textbf{53.6} & \textbf{85.3} & \textbf{38.5} & \textbf{67.9}
        & \textbf{48.7}
        & \textbf{+4.7} \\

        \cmidrule(lr){2-14}

        & CLIP-KD
        & 53.4 & 70.9 & 66.3
        & 45.6 & 65.2 & 41.4
        & 51.0 & 77.2 & 35.3 & 63.1
        & 51.6 & -- \\

        \oursrow
        & \quad + {\small \ours}
        & \textbf{57.3} & \textbf{73.1} & \textbf{68.5}
        & \textbf{49.5} & \textbf{69.8} & \textbf{44.7}
        & \textbf{54.7} & \textbf{80.6} & \textbf{38.8} & \textbf{67.6}
        & \textbf{55.3}
        & \textbf{+3.5} \\

        \midrule

        \Block[fill=dataset_gray]{4-1}
        {\rotatebox[origin=c]{90}{\emph{DC-M}}}

        & CLIP+FD
        & 50.0 & 74.0 & 67.7
        & 42.5 & 60.4 & 38.7
        & 43.9 & 71.4 & 28.6 & 53.2
        & 51.7 & -- \\

        \oursrow
        & \quad + {\small \ours}
        & \textbf{51.6} & \textbf{74.3} & \textbf{68.1}
        & \textbf{44.8} & \textbf{61.5} & \textbf{40.4}
        & \textbf{45.5} & \textbf{75.5} & \textbf{30.3} & \textbf{55.5}
        & \textbf{53.6}
        & \textbf{+1.7} \\

        \cmidrule(lr){2-14}

        & CLIP-KD
        & 52.8 & 74.0 & 68.1
        & 45.8 & 62.6 & 41.1
        & 46.6 & 71.5 & 30.4 & 55.1
        & 56.0 & -- \\

        \oursrow
        & \quad + {\small \ours}
        & \textbf{54.4} & \textbf{74.2} & \textbf{68.9}
        & \textbf{47.2} & \textbf{64.9} & \textbf{42.3}
        & \textbf{47.4} & \textbf{71.6} & \textbf{31.3} & \textbf{57.0}
        & \textbf{57.2}
        & \textbf{+1.1} \\

        \bottomrule
    \end{NiceTabular}
    }
\end{table}

\begin{table}[ht]
    \centering
    \caption{\textbf{Fine-grained zero-shot classification under a feature-distillation-only objective.}
    Per-dataset top-1 accuracy for the students of \autoref{tab:appendix_clip_fd}.
    Avg.\ $\Delta$ denotes the average performance difference with respect to the corresponding unweighted baseline across all reported datasets.}
    \vspace{-0.5em}
    \label{tab:appendix_clip_fd_coop10}
    \setlength{\tabcolsep}{8pt}
    \resizebox{0.99\linewidth}{!}{
    \begin{NiceTabular}{@{\hspace{5pt}}c@{\hspace{6pt}}lccccccccccc}

        \toprule
        &
        \multirow{-2}{*}{\textbf{Method}}
        & \rotatebox{80}{ Caltech}
        & \rotatebox{80}{ Pets}
        & \rotatebox{80}{ Cars}
        & \rotatebox{80}{ Flowers}
        & \rotatebox{80}{ Food}
        & \rotatebox{80}{ Aircraft}
        & \rotatebox{80}{ SUN}
        & \rotatebox{80}{ DTD}
        & \rotatebox{80}{ UCF}
        & \rotatebox{80}{ Average}
        &
        \multirow{-2.4}{*}{ \textbf{Avg.} $\Delta$}
        \rule{0pt}{2.6em} \\
        \midrule

        \Block[fill=dataset_gray]{4-1}
        {\rotatebox[origin=c]{90}{\emph{CC12M}}}

        & CLIP+FD
        & 78.4 & 72.9 & 28.8 & 38.3 & 54.2 & \textbf{4.5} & 50.6 & \textbf{28.3} & 43.3
        & 44.4 & -- \\

        \oursrow
        & \quad + {\small \ours}
        & \textbf{87.0} & \textbf{75.8} & \textbf{35.5}
        & \textbf{42.7} & \textbf{58.7} & 4.3
        & \textbf{56.2} & 28.2 & \textbf{49.7}
        & \textbf{48.7} & \textbf{+4.3} \\

        \cmidrule(lr){2-13}

        & CLIP-KD
        & 86.7 & 84.1 & 38.6 & 46.9 & 60.1 & 5.8 & 59.3 & 34.7 & 48.2
        & 51.6 & -- \\

        \oursrow
        & \quad + {\small \ours}
        & \textbf{89.3} & \textbf{84.6} & \textbf{41.9}
        & \textbf{50.5} & \textbf{64.4} & \textbf{8.3}
        & \textbf{64.0} & \textbf{39.5} & \textbf{55.0}
        & \textbf{55.3} & \textbf{+3.7} \\

        \midrule

        \Block[fill=dataset_gray]{4-1}
        {\rotatebox[origin=c]{90}{\emph{DC-M}}}

        & CLIP+FD
        & 87.4 & 64.6 & 58.1 & 38.6 & 67.3 & 3.9 & 57.9 & 38.5 & \textbf{48.7}
        & 51.7 & -- \\

        \oursrow
        & \quad + {\small \ours}
        & \textbf{90.0} & \textbf{66.1} & \textbf{59.7}
        & \textbf{43.0} & \textbf{69.9} & \textbf{5.6}
        & \textbf{59.7} & \textbf{41.4} & 47.1
        & \textbf{53.6} & \textbf{+1.9} \\

        \cmidrule(lr){2-13}

        & CLIP-KD
        & 90.5 & 70.0 & 65.4 & \textbf{46.2} & 70.4 & 5.5 & 60.3 & \textbf{44.0} & 51.6
        & 56.0 & -- \\

        \oursrow
        & \quad + {\small \ours}
        & \textbf{91.4} & \textbf{74.9} & \textbf{67.3}
        & 44.4 & \textbf{72.0} & \textbf{7.0}
        & \textbf{61.5} & 43.1 & \textbf{52.9}
        & \textbf{57.2} & \textbf{+1.2} \\

        \bottomrule
    \end{NiceTabular}
    }
\end{table}

\begin{table}[t]
    \centering
    \caption{\textbf{Feature-distillation weight ablation.}
    ImageNet-1k zero-shot (ZS) and linear-probing (LP) accuracy of {\small CLIP+FD} and {\small CLIP-KD}, with and without {\small\ours}, trained for 20k steps on {\small CC12M}.
    All {\small FD} terms share the weight $\lambda_{\mathrm{FD}} \in \{1, 3, 8\}$, and $\lambda_{\mathrm{FD}}=8$ is the setting used in the rest of the paper.}
    \label{tab:lambda_fd_sweep}
    \setlength{\tabcolsep}{15pt}
    \resizebox{0.85\linewidth}{!}{
    \begin{tabular}{lcccccc}
        \toprule
        & \multicolumn{2}{c}{$\lambda_{\mathrm{FD}} = 1$} & \multicolumn{2}{c}{$\lambda_{\mathrm{FD}} = 3$} & \multicolumn{2}{c}{\cellcolor{ours_color} $\lambda_{\mathrm{FD}} = 8$} \\
        \cmidrule(lr){2-3} \cmidrule(lr){4-5} \cmidrule(lr){6-7}
        \textbf{Method} & ZS & LP & ZS & LP & ZS & LP \\
        \midrule
        CLIP+FD
        & 30.4 & 58.2 & 36.1 & 64.4 & 43.0 & 68.9 \\
        \rowcolor{ours_color}
        \quad + {\small \ours}
        & \textbf{33.2} & \textbf{60.1} & \textbf{39.7} & \textbf{66.7} & \textbf{47.8} & \textbf{70.7} \\
        \midrule
        CLIP-KD
        & 41.9 & 62.3 & 44.5 & 62.9 & 48.3 & 68.2 \\
        \rowcolor{ours_color}
        \quad + {\small \ours}
        & \textbf{44.6} & \textbf{64.0} & \textbf{46.6} & \textbf{64.2} & \textbf{51.0} & \textbf{69.6} \\
        \bottomrule
    \end{tabular}
    }
\end{table}

\newpage
\subsection{Scaling {\small\ours} to LAION}
\label{sec:appendix:laion}

To test whether {\small\ours} carries over to a corpus of much larger scale, we train the full {\small CLIP-KD} recipe with and without {\small\ours} on 402M image-text pairs drawn from {\small LAION-2B-en}, the English subset of {\small LAION-5B}~\citep{schuhmann2022laion}, using the original web captions, for the same 50k steps as on {\small CC12M} and {\small DataComp-M}. As shown in \autoref{tab:appendix_laion}, {\small\ours} improves the average over all reported metrics by $+0.9$ points. ImageNet-1k zero-shot accuracy increases from $61.6$ to $62.3$, and all four retrieval metrics improve, with the largest gains on image-to-text retrieval ($56.7\rightarrow58.5$ on COCO and $82.4\rightarrow84.6$ on Flickr30k). Under distribution shift, ImageNet-R and ImageNet-Sketch improve by $+1.8$ and $+1.2$ points, while ImageNet-V2 stays level ($53.8$ vs.\ $53.7$). Weighted $k$-NN accuracy improves from $72.0$ to $72.6$, while linear probing is unchanged at $76.6$.

\begin{table}[ht!]
    \centering
    \caption{\textbf{Scaling {\small\ours} to LAION.}
    All students use the same ViT-B/16 architecture and are trained for 50k steps on the 402M-pair LAION corpus with its original web captions.
    We report ImageNet-1k zero-shot, linear probing, weighted $k$-NN, distribution-shift classification, image-text retrieval, and average fine-grained classification performance.
    Avg.\ $\Delta$ denotes the average performance difference with respect to CLIP-KD across all reported metrics.}
    \vspace{-0.5em}
    \label{tab:appendix_laion}
    \setlength{\tabcolsep}{4pt}
    \resizebox{0.99\linewidth}{!}{
    \begin{NiceTabular}{@{\hspace{4pt}}c@{\hspace{5pt}} lcccccccccccc}

        \toprule
        &
        \multirow{3.2}{*}{\quad \textbf{Method}}
        & \multicolumn{3}{c}{ImageNet-1k}
        & \multicolumn{3}{c}{Distrib. Shift}
        & \multicolumn{2}{c}{I2T retrieval}
        & \multicolumn{2}{c}{T2I retrieval}
        & \multirow{2}{*}{\shortstack{Fine-\\grained}}
        & \multirow{2}{*}{\textbf{Avg.\ $\Delta$}}\\

        \cmidrule(lr){3-5}
        \cmidrule(lr){6-8}
        \cmidrule(lr){9-10}
        \cmidrule(lr){11-12}

        &
        & {\small ZS} & {\small LP} & {\small \eliast{$k$-}NN}
        & {\small IN-V2} & {\small IN-R} & {\small IN-S}
        & {\small COCO} & {\small Flickr}
        & {\small COCO} & {\small Flickr}
        &
        & \\
        \midrule

        & Teacher: PE-Core-G14
        & 85.4 & 89.5 & 85.5
        & 80.2 & 96.5 & 76.5
        & 75.4 & 96.2 & 58.1 & 85.7
        & 85.1 & --\\

        \midrule

        \Block[fill=dataset_gray]{2-1}
        {\rotatebox[origin=c]{90}{\scriptsize\emph{LAION}}}

        & CLIP-KD
        & 61.6 & \textbf{76.6} & 72.0
        & \textbf{53.8} & 74.3 & 49.5
        & 56.7 & 82.4 & 38.8 & 67.4
        & 65.0 & -- \\

        \oursrow
        & \quad + {\small \ours}
        & \textbf{62.3} & \textbf{76.6} & \textbf{72.6}
        & 53.7 & \textbf{76.1} & \textbf{50.7}
        & \textbf{58.5} & \textbf{84.6} & \textbf{39.9} & \textbf{68.1}
        & \textbf{65.1}
        & \textbf{+0.9} \\

        \bottomrule
    \end{NiceTabular}
    }
\end{table}

The fine-grained results in \autoref{tab:appendix_laion_coop10} are more balanced: {\small\ours} improves Pets ($+2.0$), Flowers ($+1.9$), DTD ($+0.7$) and Aircraft ($+0.4$), matches {\small CLIP-KD} on SUN397, and trails it on the remaining four evaluation datasets, leaving the average nearly unchanged ($65.0\rightarrow65.1$). The overall gain on {\small LAION} is thus smaller than on {\small CC12M} ($+3.5$) and {\small DataComp-M} ($+1.1$), but it remains positive, driven by the alignment-sensitive evaluations: zero-shot classification and retrieval. {\small LAION} is itself collected by filtering on a {\small CLIP} image-text similarity threshold, which leaves less alignment variability for {\small\ours} to exploit. This is consistent with the filtering and recaptioning results, where the benefit of {\small\ours} depends on how much misalignment remains in the training corpus.

\begin{table}[ht!]
    \centering
    \caption{\textbf{Fine-grained zero-shot classification on LAION.}
    Per-dataset top-1 accuracy for the students of \autoref{tab:appendix_laion}.
    Avg.\ $\Delta$ denotes the average performance difference with respect to CLIP-KD across all reported datasets.}
    \vspace{-0.5em}
    \label{tab:appendix_laion_coop10}
    \setlength{\tabcolsep}{8pt}
    \resizebox{0.99\linewidth}{!}{
    \begin{NiceTabular}{@{\hspace{5pt}}c@{\hspace{6pt}}lccccccccccc}

        \toprule
        &
        \multirow{-2}{*}{\textbf{Method}}
        & \rotatebox{80}{ Caltech}
        & \rotatebox{80}{ Pets}
        & \rotatebox{80}{ Cars}
        & \rotatebox{80}{ Flowers}
        & \rotatebox{80}{ Food}
        & \rotatebox{80}{ Aircraft}
        & \rotatebox{80}{ SUN}
        & \rotatebox{80}{ DTD}
        & \rotatebox{80}{ UCF}
        & \rotatebox{80}{ Average}
        &
        \multirow{-2.4}{*}{ \textbf{Avg.} $\Delta$}
        \rule{0pt}{2.6em} \\
        \midrule

        & Teacher: PE-Core-G14
        & 97.2 & 96.0 & 94.4 & 89.2 & 93.0 & 70.1 & 77.0 & 63.7 & 85.2
        & 85.1 & -- \\

        \midrule

        \Block[fill=dataset_gray]{2-1}
        {\rotatebox[origin=c]{90}{\scriptsize\emph{LAION}}}

        & CLIP-KD
        & \textbf{94.4} & 84.0 & \textbf{80.8} & 56.4 & \textbf{72.7} & 12.3 & \textbf{66.1} & 54.6 & \textbf{63.8}
        & 65.0 & -- \\

        \oursrow
        & \quad + {\small \ours}
        & 94.0 & \textbf{86.0} & 79.7
        & \textbf{58.3} & 71.5 & \textbf{12.7}
        & \textbf{66.1} & \textbf{55.3} & 62.7
        & \textbf{65.1} & \textbf{+0.1} \\

        \bottomrule
    \end{NiceTabular}
    }
\end{table}

\subsection{\rebuttal{Robustness across seeds and student architectures}}
\label{sec:appendix:seeds}\label{sec:appendix:students}

\noindent\rebuttal{\textbf{Random seed.} To measure the variation between runs, we train {\small CLIP-KD} and {\small CLIP-KD}\,+\,{\small\ours} on {\small DataComp-M} for 20k steps with three seeds each, every seed changing both the initialization of the student and the order of the data. \autoref{tab:seeds} reports the mean and standard deviation over the three seeds. {\small\ours} improves every metric for every seed, and its average gain over the reported metrics is $+1.21 \pm 0.12$ points.}

\begin{table}[h]
    \centering
    \color{rebuttal_color}
    \caption{\textbf{Variation across seeds.} {\small CLIP-KD} and {\small CLIP-KD}\,+\,{\small\ours} on {\small DataComp-M} (20k steps), mean $\pm$ standard deviation over three seeds. Average is the mean over all reported metrics.}
    \label{tab:seeds}
    \setlength{\tabcolsep}{3pt}
    \resizebox{\linewidth}{!}{
    \begin{tabular}{lcccccccc}
        \toprule
        & ZS & LP & $k$-NN & Dist.\ shift & I2T & T2I & Fine-grained & Average \\
        \midrule
        {\small CLIP-KD} & 44.89{\scriptsize\,$\pm$\,0.22} & 69.73{\scriptsize\,$\pm$\,0.14} & 62.65{\scriptsize\,$\pm$\,0.26} & 41.02{\scriptsize\,$\pm$\,0.20} & 50.15{\scriptsize\,$\pm$\,0.89} & 35.64{\scriptsize\,$\pm$\,0.34} & 48.99{\scriptsize\,$\pm$\,0.15} & 47.35{\scriptsize\,$\pm$\,0.14} \\
        \quad + {\small\ours} & 45.99{\scriptsize\,$\pm$\,0.35} & 70.18{\scriptsize\,$\pm$\,0.20} & 63.40{\scriptsize\,$\pm$\,0.28} & 42.52{\scriptsize\,$\pm$\,0.25} & 51.78{\scriptsize\,$\pm$\,0.60} & 36.70{\scriptsize\,$\pm$\,0.54} & 50.09{\scriptsize\,$\pm$\,0.16} & 48.56{\scriptsize\,$\pm$\,0.03} \\
        \midrule
        Gain & +1.10{\scriptsize\,$\pm$\,0.21} & +0.46{\scriptsize\,$\pm$\,0.07} & +0.75{\scriptsize\,$\pm$\,0.29} & +1.50{\scriptsize\,$\pm$\,0.36} & +1.63{\scriptsize\,$\pm$\,0.37} & +1.06{\scriptsize\,$\pm$\,0.77} & +1.10{\scriptsize\,$\pm$\,0.24} & \textbf{+1.21{\scriptsize\,$\pm$\,0.12}} \\
        \bottomrule
    \end{tabular}
    }
\end{table}

\noindent\rebuttal{\textbf{Student architecture.} We train two additional students on {\small CC12M} for 20k steps, a ViT-S/16 and a ResNet-50, with the same teacher and recipe as the ViT-B/16 student (\autoref{tab:students}). {\small\ours} improves every reported metric but one for ViT-S/16, and all of them for ResNet-50, with average gains of $+1.1$ and $+1.7$ points.}

\begin{table}[h]
    \centering
    \color{rebuttal_color}
    \caption{\textbf{Other student architectures.} {\small CLIP-KD} students trained on {\small CC12M} for 20k steps, with and without {\small\ours}. Avg.\ $\Delta$ denotes the average performance difference with respect to the {\small CLIP-KD} student of the same architecture across all reported metrics.}
    \label{tab:students}
    \resizebox{\linewidth}{!}{
    \begin{tabular}{llcccccccc}
        \toprule
        Student & Method & ZS & LP & $k$-NN & Dist.\ shift & I2T & T2I & Fine-grained & Avg.\ $\Delta$ \\
        \midrule
        \multirow{2}{*}{ViT-S/16} & {\small CLIP-KD} & 42.6 & 64.4 & 59.6 & 38.5 & 53.0 & 40.0 & 40.8 & -- \\
        & \quad + {\small\ours} & \textbf{43.1} & \textbf{64.9} & \textbf{60.1} & \textbf{39.4} & \textbf{55.4} & \textbf{41.0} & \textbf{42.3} & \textbf{+1.1} \\
        \midrule
        \multirow{2}{*}{ResNet-50} & {\small CLIP-KD} & 47.1 & 66.7 & 62.4 & 44.6 & 59.2 & 43.6 & 45.3 & -- \\
        & \quad + {\small\ours} & \textbf{48.2} & \textbf{66.9} & \textbf{62.6} & \textbf{45.6} & \textbf{62.9} & \textbf{46.0} & \textbf{47.3} & \textbf{+1.7} \\
        \midrule
        \multirow{2}{*}{ViT-B/16} & {\small CLIP-KD} & 48.3 & 68.2 & 62.6 & 45.4 & 59.4 & 45.0 & 47.1 & -- \\
        & \quad + {\small\ours} & \textbf{51.0} & \textbf{69.6} & \textbf{64.3} & \textbf{47.7} & \textbf{63.4} & \textbf{47.7} & \textbf{49.8} & \textbf{+2.6} \\
        \bottomrule
    \end{tabular}
    }
\end{table}

\newpage
\subsection{\rebuttal{Variants of the weighting}}
\label{sec:appendix:variants}

\rebuttal{We compare {\small\ours} with two variants of its weighting: one changes the form of the weight, the other the losses it applies to.}

\rebuttal{\paragraph{Weights proportional to the score.} \autoref{fig:aw_sharpness} varies the sharpness of our weight. Here we compare it with a weight of a different form, proportional to the teacher score,
\begin{equation}
w_\ia = \frac{\max(s_\ia, 0)}{\mu},
\end{equation}
which also equals 1 at the median score $\mu$. On {\small CC12M} (20k steps, \autoref{tab:proportional}), this rule improves over {\small CLIP-KD} but less than {\small\ours} ($+1.5$ against $+2.6$ points on average), and {\small\ours} is better on every reported metric.}

\begin{table}[h]
    \centering
    \color{rebuttal_color}
    \caption{\textbf{Weights proportional to the score.} {\small CLIP-KD} students trained on {\small CC12M} for 20k steps. Avg.\ $\Delta$ denotes the average performance difference with respect to {\small CLIP-KD} across all reported metrics.}
    \label{tab:proportional}
    \resizebox{\linewidth}{!}{
    \begin{tabular}{lcccccccc}
        \toprule
        & ZS & LP & $k$-NN & Dist.\ shift & I2T & T2I & Fine-grained & Avg.\ $\Delta$ \\
        \midrule
        {\small CLIP-KD} & 48.3 & 68.2 & 62.6 & 45.4 & 59.4 & 45.0 & 47.1 & -- \\
        \quad + proportional weights & 50.1 & 69.1 & 63.8 & 46.7 & 61.4 & 46.6 & 48.5 & +1.5 \\
        \quad + {\small\ours} & \textbf{51.0} & \textbf{69.6} & \textbf{64.3} & \textbf{47.7} & \textbf{63.4} & \textbf{47.7} & \textbf{49.8} & \textbf{+2.6} \\
        \bottomrule
    \end{tabular}
    }
\end{table}

\rebuttal{\paragraph{A symmetric variant.} {\small\ours} lowers the weight of the contrastive losses of weakly aligned pairs and leaves their distillation losses unchanged. A variant also raises the distillation weight of these pairs:
\begin{equation}
\mathcal L^{\mathrm{\ours}_s}_{\mathrm{CLIP\text{-}KD}}
=
\frac{1}{B}
\sum_{\ia=1}^{B}
\Bigl[
w_\ia
\left(\ell_{\mathrm{CLIP},\ia} + \lambda_{\mathrm{ICL}}\ell_{\mathrm{ICL},\ia}\right)
+
(2 - w_\ia)
\left(\lambda_{\mathrm{CRD}}\ell_{\mathrm{CRD},\ia} + \lambda_{\mathrm{FD}}\ell_{\mathrm{FD},\ia}\right)
\Bigr],
\end{equation}
which differs from \autoref{eq:awd_clipkd} only by the factor $(2 - w_\ia)$ on the distillation terms. Since $w_\ia \in (0,2)$, the two weights are symmetric around 1. A weakly aligned pair ($w_\ia<1$) thus receives a distillation weight above 1, and a well-aligned pair, whose caption already provides reliable supervision, a distillation weight below 1. Unlike in {\small\ours}, the two weights sum to 2 for every pair, so that this variant redistributes the supervision of a pair between the two groups of losses rather than rescaling it. We denote this variant {\small\ours}$_s$ and train it with our full recipe (50k steps) on both corpora (\autoref{tab:symmetric}). {\small\ours}$_s$ performs on par with {\small\ours}: it is ahead on {\small DataComp-M} ($+1.8$ against $+1.1$ points on average), where it improves every metric but IN-Sketch, and slightly behind on {\small CC12M} ($+3.1$ against $+3.5$), mostly on distribution shift (IN-R and IN-S) and fine-grained recognition. {\small\ours}$_s$ is therefore another instantiation of our {\small\ours} distillation principle: as in {\small\ours}, a weakly aligned pair relies more on the teacher than on its caption.}

\begin{table}[h]
    \centering
    \color{rebuttal_color}
    \caption{\textbf{A symmetric variant of {\small\ours}.} {\small CLIP-KD}, {\small\ours} and its symmetric variant {\small\ours}$_s$ trained for 50k steps. The {\small CLIP-KD} and {\small\ours} rows are those of \autoref{tab:cc12m_alignment_aware_imagenet}. Avg.\ $\Delta$ denotes the average performance difference with respect to {\small CLIP-KD} across all reported metrics.}
    \label{tab:symmetric}
    \setlength{\tabcolsep}{4pt}
    \resizebox{\linewidth}{!}{
    \begin{tabular}{llcccccccccccc}
        \toprule
        & & \multicolumn{3}{c}{ImageNet-1k} & \multicolumn{3}{c}{Distribution shift} & \multicolumn{2}{c}{I2T retrieval} & \multicolumn{2}{c}{T2I retrieval} & \multirow{2}{*}{\shortstack{Fine-\\grained}} & \multirow{2}{*}{\textbf{Avg.\ $\Delta$}} \\
        \cmidrule(lr){3-5}\cmidrule(lr){6-8}\cmidrule(lr){9-10}\cmidrule(lr){11-12}
        Corpus & Method & ZS & LP & $k$-NN & IN-V2 & IN-R & IN-S & COCO & Flickr & COCO & Flickr & & \\
        \midrule
        \multirow{3}{*}{CC12M} & {\small CLIP-KD} & 53.4 & 70.9 & 66.3 & 45.6 & 65.2 & 41.4 & 51.0 & 77.2 & 35.3 & 63.1 & 51.6 & -- \\
        & \quad + {\small\ours} & \textbf{57.3} & \textbf{73.1} & \textbf{68.5} & \textbf{49.5} & \textbf{69.8} & \textbf{44.7} & 54.7 & 80.6 & \textbf{38.8} & \textbf{67.6} & \textbf{55.3} & \textbf{+3.5} \\
        & \quad + {\small\ours}$_s$ & 57.1 & 72.9 & 68.0 & \textbf{49.5} & 68.5 & 43.4 & \textbf{54.9} & \textbf{80.7} & 38.7 & 66.7 & 54.1 & +3.1 \\
        \midrule
        \multirow{3}{*}{DataComp-M} & {\small CLIP-KD} & 52.8 & 74.0 & 68.1 & 45.8 & 62.6 & 41.1 & 46.6 & 71.5 & 30.4 & 55.1 & 56.0 & -- \\
        & \quad + {\small\ours} & 54.4 & 74.2 & 68.9 & 47.2 & 64.9 & \textbf{42.3} & 47.4 & 71.6 & 31.3 & 57.0 & 57.2 & +1.1 \\
        & \quad + {\small\ours}$_s$ & \textbf{55.1} & \textbf{75.2} & \textbf{69.5} & \textbf{47.7} & \textbf{65.2} & 42.1 & \textbf{48.4} & \textbf{72.3} & \textbf{32.3} & \textbf{57.7} & \textbf{57.9} & \textbf{+1.8} \\
        \bottomrule
    \end{tabular}
    }
\end{table}

\newpage
\clearpage
\subsection{\rebuttal{What a low teacher score flags}}
\label{sec:appendix:low_score}

\begin{figure}[h!]
\centering
\color{rebuttal_color}
\setlength{\tabcolsep}{2.5pt}
\begin{tabular}{@{}*{3}{p{0.148\linewidth}}@{\hspace{12pt}}*{3}{p{0.148\linewidth}}@{}}
\multicolumn{3}{c}{\small CC12M, deciles 1--2} & \multicolumn{3}{c}{\small CC12M, deciles 8--10} \\[0pt]
\centering\scriptsize\makebox[\linewidth]{\textit{4 yes, 1 partly}} & \centering\scriptsize\makebox[\linewidth]{\textit{3 partly, 2 no}} & \centering\scriptsize\makebox[\linewidth]{\textit{3 yes, 2 partly}} & \centering\scriptsize\makebox[\linewidth]{\textit{4 yes, 1 partly}} & \centering\scriptsize\makebox[\linewidth]{\textit{5 yes}} & \centering\scriptsize\makebox[\linewidth]{\textit{5 yes}} \tabularnewline[-1pt]
\centering \includegraphics[width=\linewidth,height=1.7cm,keepaspectratio]{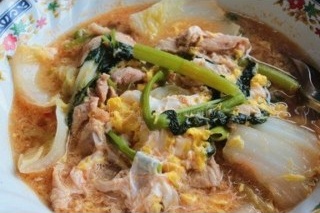} & \centering \includegraphics[width=\linewidth,height=1.7cm,keepaspectratio]{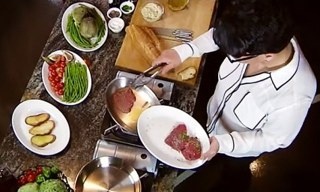} & \centering \includegraphics[width=\linewidth,height=1.7cm,keepaspectratio]{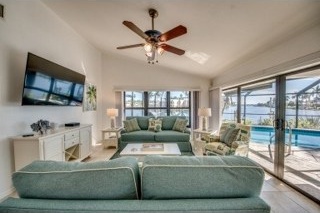} & \centering \includegraphics[width=\linewidth,height=1.7cm,keepaspectratio]{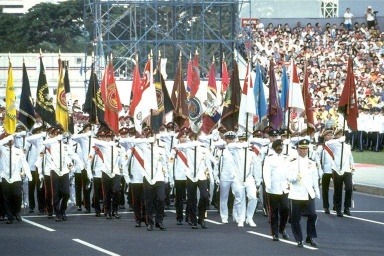} & \centering \includegraphics[width=\linewidth,height=1.7cm,keepaspectratio]{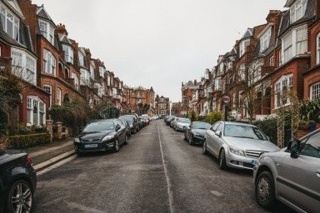} & \centering \includegraphics[width=\linewidth,height=1.7cm,keepaspectratio]{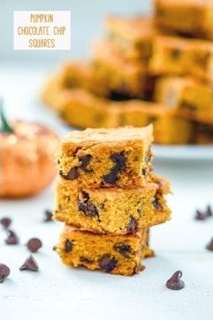} \tabularnewline
\raggedright\scriptsize ``Sukiyaki with soup and pork. The Sukiyaki with soup\dots'' & \raggedright\scriptsize ``Up to 44\% Off Dinner with Fondue and Live Cooking\dots'' & \raggedright\scriptsize ``Sofa Sleeper in this room'' & \raggedright\scriptsize ``National Day Parade 1995 at the Padang\dots'' & \raggedright\scriptsize ``View of a residential street in Muswell Hill, London, UK'' & \raggedright\scriptsize ``Head-on view of a stack of three pumpkin chocolate chip\dots'' \tabularnewline
\end{tabular}\\[2pt]
\begin{tabular}{@{}*{3}{p{0.148\linewidth}}@{\hspace{12pt}}*{3}{p{0.148\linewidth}}@{}}
\multicolumn{3}{c}{\small DataComp-M, deciles 1--2} & \multicolumn{3}{c}{\small DataComp-M, deciles 8--10} \\[0pt]
\centering\scriptsize\makebox[\linewidth]{\textit{5 no}} & \centering\scriptsize\makebox[\linewidth]{\textit{5 no}} & \centering\scriptsize\makebox[\linewidth]{\textit{5 no}} & \centering\scriptsize\makebox[\linewidth]{\textit{4 yes, 1 partly}} & \centering\scriptsize\makebox[\linewidth]{\textit{5 yes}} & \centering\scriptsize\makebox[\linewidth]{\textit{5 yes}} \tabularnewline[-1pt]
\centering \includegraphics[width=\linewidth,height=1.7cm,keepaspectratio]{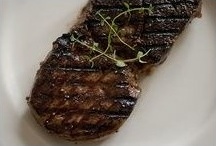} & \centering \includegraphics[width=\linewidth,height=1.7cm,keepaspectratio]{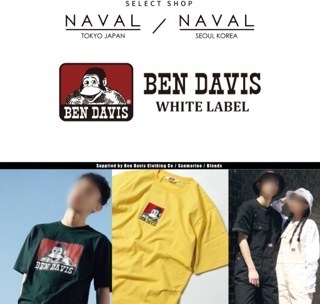} & \centering \includegraphics[width=\linewidth,height=1.7cm,keepaspectratio]{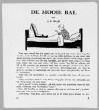} & \centering \includegraphics[width=\linewidth,height=1.7cm,keepaspectratio]{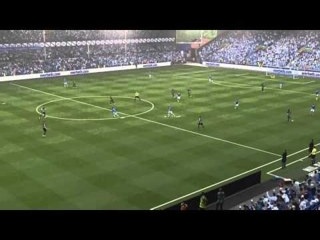} & \centering \includegraphics[width=\linewidth,height=1.7cm,keepaspectratio]{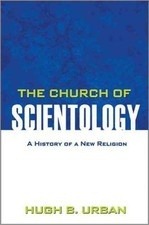} & \centering \includegraphics[width=\linewidth,height=1.7cm,keepaspectratio]{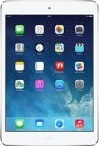} \tabularnewline
\raggedright\scriptsize ``genialne sztuczki'' & \raggedright\scriptsize ``9580031\_\allowbreak 1.jpg'' & \raggedright\scriptsize ``TO DO: alt text'' & \raggedright\scriptsize ``FIFA 15 Leon Osman , Everton vs Barcelona'' & \raggedright\scriptsize ``The Church of Scientology A History of a New Religion\dots'' & \raggedright\scriptsize ``Apple iPad Mini 2 64GB Wi Fi with 79 Retina\dots'' \tabularnewline
\end{tabular}\\[2pt]
\vspace{-4pt}
\caption{\textbf{Image-text pairs from the lowest and highest teacher-score deciles.} Three pairs per corpus and score band, taken from the 100 pairs of the human study. Above each image, in italics: the answers of the five annotators on whether the caption describes the image (yes, partly or no). Below it: its caption (truncated when long).}
\label{fig:score_examples}
\end{figure}

\rebuttal{This section examines the pairs that receive a low teacher alignment score in each corpus, first with a human study (top of \autoref{tab:human_study}, \autoref{fig:score_examples}) and then with automatic statistics on a larger sample (bottom of \autoref{tab:low_score_statistics}).}

\rebuttal{\paragraph{Human study.} Five annotators independently label 100 pairs, sampled uniformly over the teacher-score deciles of each corpus (54 from {\small CC12M}, 46 from {\small DataComp-M}). The annotators see neither the corpus nor the score. For each pair, they say whether the caption describes the image (yes, partly or no), give the type of the image, and rate how informative the caption is on its own, from 1 to 5. Two annotators agree on whether a caption describes its image for 85\% of the pairs on average (Cohen's $\kappa=0.63$), and on the image type for 76\% ($\kappa=0.66$). The top of \autoref{tab:human_study} compares the three lowest score deciles with the others. On {\small DataComp-M}, 81\% of the low-score captions are judged not to describe their image, against 33\% for the other pairs, and low-score images are more often graphics, screenshots or blank images. On {\small CC12M}, only 13\% of the low-score captions are judged not to describe their image (6\% for the other pairs): most are judged to describe it, fully or partly, and their images are as often photographs as in the rest of the corpus. \autoref{fig:score_examples} shows pairs from both ends of the score range.}

\begin{table}[h!]
    \centering
    \color{rebuttal_color}
    \caption{\textbf{Image-text pairs by teacher-score band.}
    Pairs in the three lowest teacher-score deciles of their corpus and in the other deciles. \emph{Human study:} share of the labels of five annotators on 100 pairs. Non-photographic images are graphics, screenshots, documents and blank images, and caption quality is the mean rating, from 1 (not a description) to 5 (fluent and specific), of the caption judged without the image. \emph{Automatic statistics:} share of pairs on random samples of 631k {\small DataComp-M} and 282k {\small CC12M} pairs, with image types predicted zero-shot by CLIP ViT-L/14. The first row counts pairs whose image is a screenshot, document, logo, chart or blank image, or whose caption is a file name.
    }
    \label{tab:human_study}\label{tab:low_score_statistics}
    \small
    \begin{tabular}{lcccc}
        \toprule
        & \multicolumn{2}{c}{DataComp-M} & \multicolumn{2}{c}{CC12M} \\
        \cmidrule(lr){2-3}\cmidrule(lr){4-5}
        Teacher-score deciles & 1--3 & 4--10 & 1--3 & 4--10 \\
        \midrule
        \multicolumn{5}{@{}l}{\emph{Human study}} \\
        Number of pairs & 16 & 30 & 18 & 36 \\
        Caption judged not to describe the image & 81\% & 33\% & 13\% & 6\% \\
        Caption judged to fully describe the image & 8\% & 33\% & 51\% & 66\% \\
        Non-photographic image & 40\% & 31\% & 17\% & 24\% \\
        Caption quality (1--5) & 1.7 & 2.7 & 3.3 & 3.8 \\
        \midrule
        \multicolumn{5}{@{}l}{\emph{Automatic statistics}} \\
        Non-photographic image or file-name caption & 56\% & 40\% & 30\% & 29\% \\
        File-name caption & 15.1\% & 2.3\% & 0.0\% & 0.0\% \\
        Caption of at most two words & 54\% & 22\% & 0.3\% & 0.0\% \\
        Near-blank image & 2.5\% & 0.7\% & 0.4\% & 0.1\% \\
        \bottomrule
    \end{tabular}
\end{table}

\rebuttal{\paragraph{Automatic statistics.} The same contrast appears on random samples of 631k {\small DataComp-M} pairs and 282k {\small CC12M} pairs (bottom of \autoref{tab:low_score_statistics}). The image type is predicted zero-shot by CLIP ViT-L/14, a model independent of the teacher, and the caption properties come from simple rules. On {\small DataComp-M}, the three lowest deciles contain more non-photographic images and many more file names and one- or two-word captions than the other deciles. On {\small CC12M}, the three lowest deciles do not differ from the others on any of these measures.}

\rebuttal{\paragraph{Alignment filtering versus quality filtering.} These results separate two reasons for removing a pair. Quality filters, such as rules on the caption length or on the image, remove pairs that carry no usable signal for any objective, independently of how well the caption matches the image. Filtering on the teacher alignment score targets the correspondence itself. On a raw pool such as {\small DataComp-M}, the two overlap: a low score also flags blank images and captions that describe nothing (\autoref{tab:low_score_statistics}), which explains why alignment filtering helps there. On a curated corpus such as {\small CC12M}, where such pairs were removed at construction, a low score mostly flags usable pairs whose caption describes the image only partly. Dropping them discards useful teacher supervision, which is why filtering hurts while {\small\ours} helps. Our argument is therefore against filtering on the alignment score alone, not against quality filtering, which {\small\ours} complements.}

\end{document}